\pdfoutput=1
\documentclass{article}

\usepackage{iclr2027_conference,times}

\usepackage{amsmath,amsfonts,bm}

\def\eqref#1{equation~\ref{#1}}

\def\1{\bm{1}}

\DeclareMathAlphabet{\mathsfit}{\encodingdefault}{\sfdefault}{m}{sl}
\SetMathAlphabet{\mathsfit}{bold}{\encodingdefault}{\sfdefault}{bx}{n}

\usepackage{hyperref}
\usepackage{url}
\usepackage{amsmath,amssymb}
\usepackage{graphicx}
\usepackage{float}
\usepackage{booktabs}
\graphicspath{{figures/}}

\title{The Factorization Was the Circuit:\\
Chinese Remainder Theorem in Transformers}

\author{Nguyen Huu Danh \\
Independent \\
\texttt{dannycodeinc@gmail.com}
}

\iclrfinalcopy

\begin{document}

\maketitle
\lhead{Preprint}

\begin{abstract}
Emergent algorithms can arise in neural networks trained on simple tasks.
Twenty-five small transformers (1-layer, no LayerNorm) trained to solve $a^{b} \bmod p$ over a range of primes $p$ exhibit perfect generalization after grokking.
We reverse engineer the emergent mechanism and find that the model first rewrites the answer as $g^{\gamma}$, and $\gamma = \log_{g}(a) \cdot b \bmod q$, where $q = p-1$ and $g$ is a primitive root of $p$.
It then splits that product using the \emph{Chinese Remainder Theorem} (CRT):
computing $\gamma \bmod m_i$ on independent streams, where $m_i$ are the prime-power factors of $q$; then recombining the residues in the unembedding.
Similar to prior work, we learn that the model uses a set of ``key'' frequencies, which index the irreducible representations.
Unlike prior work, this set is completely deterministic,
as it is the union of disjoint bands of the Fourier spectrum at the multiples of $q/m_i$.
We call these bands the CRT bands.
Through causal tests, we show that each band controls its own corresponding stream independently.
Inside the MLP, neurons are also grouped by these streams, and within each prime stream they form tori whose two circles carry the operands' residues.
Rotating one operand's circle moves the answer as the CRT predicts.
Furthermore, for prime-power streams $m_i = \ell^{e}$ (e.g., $\mathbb{Z}/16\mathbb{Z}$), the irreducible representations of these groups are filtered by order, dual to the quotient tower:
$\mathbb{Z}/\ell^{e}\mathbb{Z} \twoheadrightarrow \cdots \twoheadrightarrow \mathbb{Z}/\ell\mathbb{Z}$.
With the a priori knowledge of these irreducible representations and their frequencies, we are able to show the streams' independence causally,
as well as isolate and observe the mechanism's circuitry formation over training.
\end{abstract}

\section{Introduction}
\label{sec:intro}

Grokking is the phenomenon in which a neural network suddenly generalizes long after it has fit its training set \citep{power2022grokking}.
Models grokked on small algebraic tasks have become a testbed for mechanistic interpretability.
\citet{nanda2023progress} reverse engineered a transformer trained on modular addition: its components concentrate on a few key frequencies, which index the group's irreducible representations \citep{chughtai2023toy}, and its MLP adds the inputs with what \citet{zhong2023clock} later called the Clock mechanism.
Analytic and theoretical accounts of the same task followed \citep{gromov2023grokking, morwani2024feature, mohamadi2024grok, he2026mechanism}.

For multiplication, \citet{furuta2024interpreting} initially reported that the spectra are dense.
Reshuffling the inputs by the logarithmic map turns multiplication into addition \citep{doshi2024grokking},
and \citet{nguyen2026discretelogclock} showed that the density is an artifact of the analysis basis:
in the basis reindexed by the discrete logarithm, the spectra are sparse and the model runs a Clock on $\log(a) + \log(b)$.

This paper turns to modular exponentiation.
We train $40$ 1-layer transformers on $a^{b} \bmod p$ across nine primes and seeds; $25$ of them grok.
We reverse engineer the mechanism they learn, and it can be interpreted as follows:
\begin{enumerate}
    \item The models interpret the exponentiation $a^b \bmod p$ as $\alpha \cdot b \bmod q$ where $\alpha = \log_g(a)$, $g$ is a primitive root of $p$, and $q=p-1$.
    \item The models decompose the product $\gamma = \alpha \cdot b \bmod q$ by the Chinese Remainder Theorem (CRT).
    Writing $q$ as a product of pairwise coprime prime powers $q = \prod_{i=1}^{k} m_i$ with $m_i = \ell_i^{e_i}$, the theorem gives a ring isomorphism $\mathbb{Z}/q\mathbb{Z} \cong \prod_i \mathbb{Z}/m_i\mathbb{Z}$.
    The single product therefore splits into $k$ per-component products $\gamma \bmod m_i$, each of which can be computed independently.
    We call these computation flows \emph{CRT streams}, or \emph{CRT components}; we use the two terms interchangeably.
    \item Each stream occupies its own band of the Fourier spectrum, at the multiples of $q/m_i$.
    These bands are predetermined solely from the factorization of $q$.
    \item The neurons inside the MLP also follow this grouping.
    Within each prime stream they form tori whose two circles carry the operands' residues.
    Rotating one circle moves the answer as the CRT predicts.
    \item The unembedding $W_U$ recombines the components into the answer token $g^{\gamma}$ by constructive interference across the bands, which is CRT reconstruction carried out in the read-out.
\end{enumerate}

In modular addition, the key frequencies are found after training and differ from seed to seed \citep{nanda2023progress}.
In our case, they are determined solely by the factorization of $q$.
They are also identical across seeds, and each carries an arithmetic label.
This allows us to perform causal tests on these streams and state in advance what should happen.

\section{Related work}
\label{sec:related}

This work extends the study of networks trained on Abelian and non-Abelian group operations \citep{chughtai2023toy, stander2024grokking, wu2025towards, kvinge2026small, he2026spectral}.
Exponentiation is not a group operation, but the discrete logarithm and the CRT (Section~\ref{sec:mechanism}) reduce it to one inside each prime stream.
The closest works are \citet{africa2025learning}, who train on modular exponentiation without recovering an algorithm, and \citet{nguyen2026discretelogclock}, who reverse engineers modular multiplication in the discrete-log basis.
The CRT split builds on prior work that finds divide-and-conquer in networks \citep{mccracken2025universal, mccracken2026elementary, wei2026dihedral, hilgert2026toward}; here each subproblem is a product, and its band is known before training.
Within each prime stream, grouping neurons by frequency \citep{nanda2023progress, chughtai2023toy}, PCA of each frequency cluster \citep{moisescupareja2026geometry}, and the Clock \citep{zhong2023clock} mechanism are made possible through the stream logarithm (Section~\ref{sec:neurons}).
The same rank-4 tori as in modular addition \citep{moisescupareja2026geometry} appear here, in a task that is not addition.
Extending the finding of these tori through Vietoris-Rips persistent homology \citep{bauer2021ripser, tralie2018ripser}, we introduce a plane rotation technique, which is a generalization of \citet{engels2025not}:
we rotate one operand's circle on its torus, and the answer moves as the stream's product predicts.
For prime-power streams, the characters follow the order filtration, dual to the quotient tower;
whereas gradient flow on group composition predicts no preference by order \citep{he2026spectral}.

Appendix~\ref{app:relatedext} discusses each of these works in more detail.

\section{The CRT decomposition}
\label{sec:mechanism}

\subsection{The two mappings}
\label{sec:mech-mappings}

The discrete logarithm $\log_g \colon ((\mathbb{Z}/p\mathbb{Z})^{*}, \times) \to (\mathbb{Z}/q\mathbb{Z}, +)$ is a group isomorphism,
where $p$ is a prime, $q = p-1$, and $g$ is any \emph{primitive root} of $p$.
This means:
\begin{equation}
g^{q} \equiv 1 \pmod{p} .
\label{eq:primitive_root}
\end{equation}
By writing $a = g^{\alpha}$, exponentiation turns into multiplication in the exponent: $a^{b} = g^{\alpha b}$.
And since $g$ has order $q$ (Equation~\ref{eq:primitive_root}), the answer depends only on
\begin{equation}
\gamma \;=\; \alpha\, b \bmod q, \qquad a^{b} \;\equiv\; g^{\gamma} \pmod{p} .
\label{eq:reduction}
\end{equation}
The Chinese Remainder Theorem gives a ring isomorphism $\mathbb{Z}/q\mathbb{Z} \cong \prod_{i=1}^{k} \mathbb{Z}/m_i\mathbb{Z}$ for the prime-power factorization $q = \prod_i m_i$, so the product splits into $k$ per-component products:
\begin{equation}
\gamma \bmod m_i \;=\; \big( (\alpha \bmod m_i)\,(b \bmod m_i) \big) \bmod m_i .
\label{eq:componentwise}
\end{equation}

Each involves only the residues of the two operands modulo $m_i$.
We call this the \emph{CRT decomposition}, each $\gamma \bmod m_i$ a \emph{CRT component} or \emph{stream}, and the tuple of residues the CRT \emph{tuple}.
A prime-power component does not split further: $9 = 3^{2}$ remains the single cyclic group $\mathbb{Z}/9\mathbb{Z}$ (Section~\ref{sec:filtration}).

For example, $p = 131$ gives $q = 130 = 2 \times 5 \times 13$ and three streams;
Table~\ref{tab:components} (Appendix~\ref{app:models}) lists every prime used in this paper.

\subsection{The character basis and the predicted frequencies}
\label{sec:mech-bands}

The irreducible representations of $\mathbb{Z}/q\mathbb{Z}$ are its characters $\chi_k(x) = \exp(2\pi i k x / q)$, and the key frequencies of a model index the characters it uses \citep{nanda2023progress, chughtai2023toy}.
A function of $\gamma \bmod m$ has period $m$, so its spectrum lives on the multiples of $q/m$ (Appendix~\ref{app:methods}).
Discarding the constant and using conjugate symmetry, the frequencies of component $m$ are
\begin{equation}
F_m \;=\; \big\{\, j\,(q/m) \;:\; 1 \le j \le \lfloor m/2 \rfloor \,\big\} ,
\label{eq:band}
\end{equation}
and their union over the components is the \emph{CRT-predicted frequency set}.
The bands $F_{m_i}$ are disjoint because the $m_i$ are pairwise coprime.
To read a model's components on $\mathbb{Z}/q\mathbb{Z}$, every token-indexed map is reindexed by the discrete logarithm \citep{doshi2024grokking, nguyen2026discretelogclock}; Appendix~\ref{app:methods} gives the exact construction.

\section{Setup}
\label{sec:setup}

We train 1-layer transformers with four attention heads, $d_{\mathrm{model}} = d_{\mathrm{mlp}} = 512$, ReLU or GELU, no LayerNorm.
An input is the sequence $[a, b, =]$ and the answer is read at the last position.
We train with AdamW, on a random $60\%$ of the $(p-1)^{2}$ pairs, controlled by a seed.
A model is \emph{grokked} when it reaches $100\%$ on all pairs.
We trained $40$ 1-layer models over nine primes; $25$ grokked, and $12$ of the other $15$ settle between $99.75\%$ and $99.99\%$ (Table~\ref{tab:models}).
We centered our analysis on models with $p=83, 131, 127$.
Appendix~\ref{app:setup} gives the full training setup.
Appendix~\ref{app:beyond} repeats the tests at $p = 211$, with four streams, and at half width.

\section{The model computes on the CRT bands}
\label{sec:evidence}

A linear probe is an affine map $x \mapsto Wx + c$ trained on a frozen activation \citep{alain2016understanding, belinkov2022probing}.
A high probe reading at a location implies that the target is linearly accessible there.
We train 2 probes per CRT component $m$ along with controls to assess 2 residual stream locations: \texttt{resid\_mid} (residual stream after attention) and \texttt{resid\_post} (residual stream right before unembedding) (Figure~\ref{fig:residual}, Appendix~\ref{app:residual}).
As a control we probe a \emph{control modulus}, the smallest prime not dividing $q$.
Appendix~\ref{app:methods} gives the training details.

\subsection{What counts as chance for a per-component decode}
\label{sec:ev-floor}

Several tests below report a \emph{per-component decode}.
Writing $\hat{\gamma}$ for the discrete logarithm of the model's final answer,
\begin{equation}
A_m \;=\; \Pr\big[\, \hat{\gamma} \equiv \gamma \pmod{m} \,\big] ,
\label{eq:decode}
\end{equation}
the fraction of inputs whose answer carries the correct residue modulo $m$.
Its baseline chance is not $1/m$.
Over all $(p-1)^{2}$ input pairs, $\alpha \bmod m$ and $b \bmod m$ are independent and uniform, and the zero divisors of $\mathbb{Z}/m\mathbb{Z}$ pull their product toward $0$ \citep{chen2026beyond}.
Residue $0$ is therefore the most common value of $\gamma \bmod m$, and always answering it is the best a model can do without information about that residue:
$0.750$ for $m = 2$, $0.360$ for $m = 5$, $0.259$ for $m = 9$, $0.148$ for $m = 13$ and $0.048$ for $m = 41$.
This majority-residue rate is the baseline for every test that decodes the model's answer (ablation, patching, restriction, stream swaps and rotations) and the dotted line on every probe plot.
Appendix~\ref{app:baselinechance} derives it in closed form for every component, and Appendix~\ref{app:anomalies} documents the few components that land below it.

A control modulus $c$ does not divide $q$, so neither our mechanism framework nor the derivation above applies.
There, we report the empirical majority rate, which is close to $1/c$.

\subsection{The product is formed in the MLP}
\label{sec:ev-probe}

\begin{figure}[t]
\begin{center}
\includegraphics[width=\textwidth]{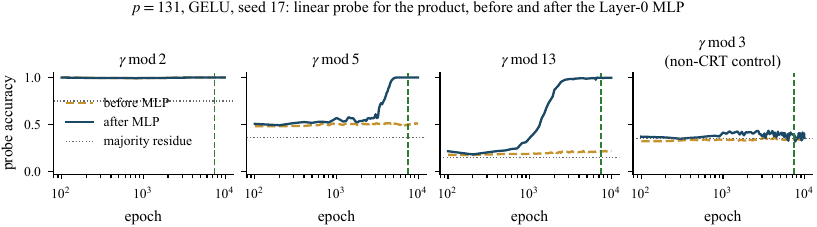}
\end{center}
\caption{Linear probe for $\gamma \bmod m$ over training, before (gold, dashed) and after (teal,
solid) the MLP, read at the answer position. Green line: the epoch at which the model
first reaches $100\%$ on all pairs. The dotted line is the majority-residue rate, which is the
baseline chance for each component respectively.}
\label{fig:probes}
\end{figure}

Using the set of linear probes at \texttt{resid\_mid}, \texttt{resid\_post} for each $m_i$ per model (and control), we probe those positions over the entire training process.
The result is consistent: the before-MLP readout stays relatively low and flat, moving by less than $0.07$ over the entire run,
while the after-MLP readout starts at the same level and climbs to $1$ as the model groks.
The control probes' readouts stay low at both positions, close to baseline chance throughout.
Figure~\ref{fig:probes} and Appendix~\ref{app:probes} show the probe readout evolution throughout the training process.
The exceptions are the mod-$2$ streams.
All mod-$2$ probes' readouts are near $1$ for both residual stream positions, throughout the training process, and across all models.
We dedicate Appendix~\ref{app:mod2} to this case.
After the MLP every stream's residue is linearly accessible.

\subsection{The answer lives on the predicted bands}
\label{sec:ev-spectrum}

To identify the frequencies that represent the MLP answer, we take the MLP output, mean-center it over the dataset, and measure its dependence on $\gamma$ at every frequency $k = 1, \ldots, \lfloor q/2 \rfloor$.
This is done by projecting it onto $\cos(2\pi k \gamma / q)$ and $\sin(2\pi k \gamma / q)$ and combining the two norms.
We summarize the result as the \emph{CRT prominence}: the mean of the per-frequency norms on the CRT-predicted set divided by the mean of the norm of the non-CRT set.
A value of one means the predicted frequencies carry no more energy than the rest.

\begin{figure}[t]
\begin{center}
\includegraphics{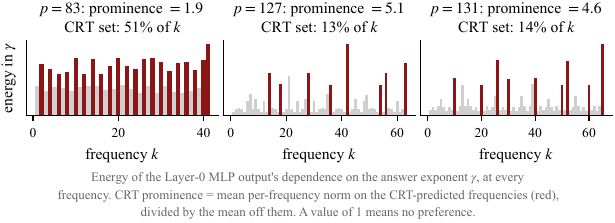}
\end{center}
\caption{Energy of the MLP output's dependence on the answer exponent $\gamma$, at every
frequency. Red bars are the CRT-predicted frequencies, named from the factorization of $q$ alone.}
\label{fig:gammaspec}
\end{figure}

Figure~\ref{fig:gammaspec} shows the spectra.
The prominence is $1.9$ to $2.0$ for $p = 83$, $4.4$ to $5.1$ for $p = 127$ and $4.5$ to $4.7$ for $p = 131$.
Each model gives its own spectrum and the range spans the three seeds of that prime; the per-model values are in Table~\ref{tab:prominence}.
They are consistently greater than $1$.

\subsection{So are the weights}
\label{sec:ev-weights}

Three linear maps in the forward pass are indexed by a value token and can therefore be read spectrally:
\textbf{1.} The embedding $W_E$ has one row per token.
\textbf{2.} The unembedding $W_U$ has one column per candidate answer, transposed so its rows are indexed by tokens.
\textbf{3.} Finally, following \citet{nanda2023progress}, the composed read-in path of head $h$ is $W_{\mathrm{neur}}^{(h)} = W_E W_V^{(h)} W_O^{(h)} W_{\mathrm{in}}$, which maps a token to the MLP pre-activations and so carries whatever that head delivers into the MLP.
For each map, we place the rows in a token order, project onto the character basis, and take the per-frequency norm (Appendix~\ref{app:methods}).

The embedding serves both operands: $a$ through its logarithm $\alpha$, $b$ as itself.
Accordingly, $W_E$ carries the CRT bands in both orders: its prominence ranging from $1.6$ to $2.6$ with rows in discrete-log order, which serves $a$, and $1.4$ to $2.7$ in natural order, which serves $b$.
The answer is $g^{\gamma}$, and $W_U$ carries the bands in discrete-log order only ($2.0$ to $5.4$; $0.9$ to $1.0$ in natural order; Appendix~\ref{app:checks}).
The MLP neurons read the two operands the same way: the $a$-side of each neuron concentrates on the CRT bands in discrete-log order and the $b$-side in natural order (Section~\ref{sec:neurons}).

Against a \emph{null distribution} of $200$ random token orders (Figure~\ref{fig:permnull}), the discrete-log order places the prominence of $W_E$ and $W_U$ $14$ to $85$ null standard deviations above the null mean and above every draw, an empirical $p \leq 0.005$ in all nine models (Appendix~\ref{app:permnull}).
The reindexing also concentrates the spectrum as both the prominence and the Gini coefficient rise (Table~\ref{tab:prominence}).

\begin{figure}[t]
\begin{center}
\includegraphics[width=\textwidth]{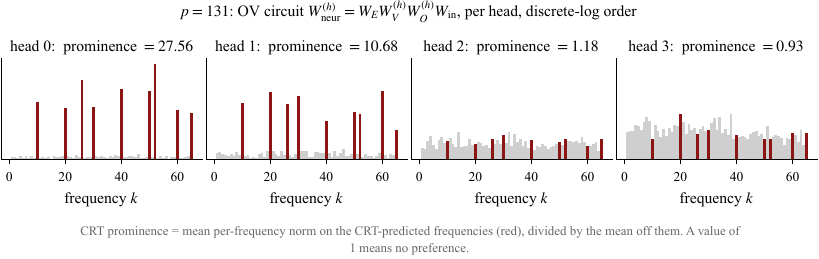}
\end{center}
\caption{The four OV circuits read separately. Two heads carry the CRT structure and two do not,
a pattern that holds in all nine models.}
\label{fig:heads}
\end{figure}

Figure~\ref{fig:heads} plots the OV circuits separately.
A head is CRT-aligned when its prominence exceeds all $200$ null draws;
by that test, exactly \emph{two of the four heads are aligned} in all nine models, and which two is seed dependent.

\begin{figure}[h]
\begin{center}
\includegraphics[width=\textwidth]{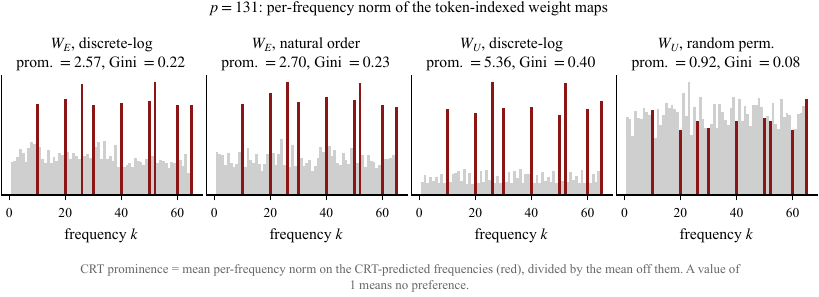}
\end{center}
\caption{Per-frequency norm of $W_E$ and $W_U$ with rows in discrete-log order, of $W_E$ in natural order, and of $W_U$ in one
random token permutation. $W_E$ carries the CRT-predicted frequencies in both orders, as it serves $a$ through $\alpha$ and $b$ as itself.
The permutation is the control: the CRT-predicted frequencies
are not prominent in an arbitrary ordering. Other primes in Appendix~\ref{app:spectra}.}
\label{fig:spectrum}
\end{figure}

\subsection{Causal interventions}
\label{sec:ev-causal}

Because each CRT band carries an arithmetic label, we can predict the consequence of each causal intervention.

\textbf{The intervention site:}
The following tests act on the MLP output at the answer position, hooking \texttt{blocks.0.mlp.hook\_post}.
For a component $m$ we build an orthonormal basis $U$ of the span of $\{\cos(2\pi k \gamma/q), \sin(2\pi k \gamma/q) : k \in F_m\}$ over the dataset, with the columns mean-centered.
Because the model has no LayerNorm, removing a subspace from the MLP output leaves the skip path untouched.
This is the intervention \citet{nanda2023progress} use for excluded loss, applied on each CRT component.

\textbf{The measurement:}
$A_m$ is the fraction of inputs for which $\log_g$ of the predicted answer is congruent to $\gamma$ modulo $m$ (Equation~\ref{eq:decode}).
Since all models grok, before any intervention, $A_m$ is $1$ for every CRT stream.
The \emph{baseline chance} for a model to produce a correct prediction $\gamma \bmod m$ follows Table~\ref{tab:floor} (with derivation in Appendix~\ref{app:baselinechance}).

\begin{figure}[t]
\begin{center}
\includegraphics{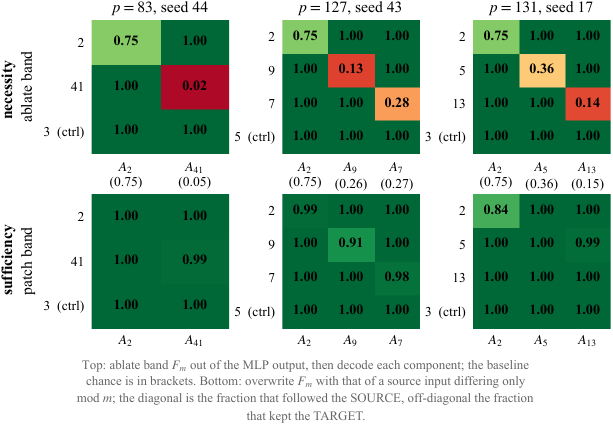}
\end{center}
\caption{Necessity (top) and sufficiency (bottom) on the same axes. Ablating a band destroys
exactly the residue it is predicted to carry; patching it from a CRT-counterfactual source
transplants exactly that residue and leaves every other component with the target.
All nine models are in Appendix~\ref{app:causalall}.}
\label{fig:causal}
\end{figure}

\textbf{Necessity:}
Ablate $F_m$ and decode every component.
Figure~\ref{fig:causal} gives the matrices.
Removing a component's band causes the component's decode to drop to its baseline chance while leaving the others' virtually untouched, including the controls.
Over all nine models the smallest off-diagonal entry is $0.960$, and the non-CRT control row never falls below $0.998$.
The mod-$2$ entry is between $0.749$ and $0.763$ across the nine models, against a majority rate of $0.750$.
This applies to almost every other component also.
Five components depart from it, all discussed in Appendix~\ref{app:anomalies}.

\textbf{Sufficiency:}
The following test rules out the possibility of a band being an incidental carrier.
For each input we replace the content of band $F_m$ in the MLP output with that of a \emph{CRT-counterfactual} source.
A counterfactual source $\gamma_s$ of target $\gamma_t$ shares the same CRT decomposition tuple except at one position.
For example, in $p=131$, the CRT tuple is $\left( \gamma \bmod 2, \gamma \bmod 5, \gamma \bmod 13 \right)$;
the target can be $0 \leftrightarrow (0, 0, 0)$ and the source can be $26 \leftrightarrow (0, 1, 0)$.
If the band carries component $m$ of the answer, the prediction's residue mod $m$ should follow the source while every other residue stays with the target.
Figure~\ref{fig:causal} shows this is what happens.
The transplanted residue follows the source on $0.762$ to $1.000$ of inputs across the nine models.
Every other component keeps the target at $0.953$ or above, and the non-CRT control rows at $0.968$ or above, with one exception reported in Appendix~\ref{app:anomalies}.

\textbf{Restriction:}
Ablation and patching both leave the rest of the MLP output in place.
The \emph{complementary test} keeps only a band and retains each neuron's means while discarding the orthogonal complement of the MLP output.
If the read-out reconstructs the answer from the bands, then restricting to the CRT bands should preserve the answer.
At a finer grain, restricting to a CRT band preserves only that component's decode.
Figure~\ref{fig:readout} shows that \textbf{both} hold: keeping all CRT bands preserves the answer at $0.966$ to $1.000$ joint accuracy across the nine models, against $0.003$ to $0.018$ for the same restriction on a randomly initialized network.
Appendix~\ref{app:readout} gives the matrices and in-depth discussion on the method.

\textbf{The same holds at the logits.}
We group the MLP neurons by stream (Section~\ref{sec:neurons}) and read each group's direct push on the logits.
Each push tracks that stream's residue of the answer.
Swapping one stream's neurons from another input changes only that residue, on $0.65$ to $1.00$ of inputs (Appendix~\ref{app:logits}).

These tests show that in a CRT stream $m$, the band carries the answer's residue mod $m$, and that the CRT bands together carry the whole answer.

\section{Inside a stream: neurons, tori and a rotation}
\label{sec:neurons}

\subsection{From Gromov's template to the stream logarithm}

For $a + b \bmod p$, \citet{gromov2023grokking} represent the preactivation of the network as $\cos(2\pi k a / p + \phi_1) + \cos(2\pi k b / p + \phi_2)$.
Inside a CRT stream $m$, the operation is a product and the same technique is not directly applicable.
For a prime $m$, the units of $\mathbb{Z}/m\mathbb{Z}$ form a cyclic group with a primitive root $\psi$.
By using discrete logarithm, we turn the product into a sum:
\begin{equation}
L(r) = \log_{\psi} r, \qquad L(r_\alpha r_b) \;\equiv\; L(r_\alpha) + L(r_b) \pmod{m-1},
\label{eq:secondlog}
\end{equation}
where $r_\alpha = \alpha \bmod m$ and $r_b = b \bmod m$.
Now the template from \citet{gromov2023grokking} is applicable.
For a neuron $n$ with preactivation $X_n$ at the answer position,
\begin{equation}
X_n \;\approx\; \mu_n + \rho_n \cos(\theta_\alpha + \phi_n) + \rho'_n \cos(\theta_b + \phi'_n), \qquad \theta_x = \tfrac{2\pi j}{m-1}\, L(r_x),
\label{eq:template}
\end{equation}
with a harmonic $j$, amplitudes $\rho_n, \rho'_n$ and phases $\phi_n, \phi'_n$, plus an offset for the non-unit residue $0$.

\subsection{One stream per neuron, one harmonic per neuron}

We record each neuron's preactivation on all $(p-1)^{2}$ inputs as a grid indexed by $(\alpha, b)$ (derivation in Appendix~\ref{app:neurons}).
Each neuron is assigned to the stream whose band carries most of that energy, as \citet{nanda2023progress} group neurons by frequency and \citet{chughtai2023toy} by representation.

\begin{figure}[t]
\begin{center}
\includegraphics{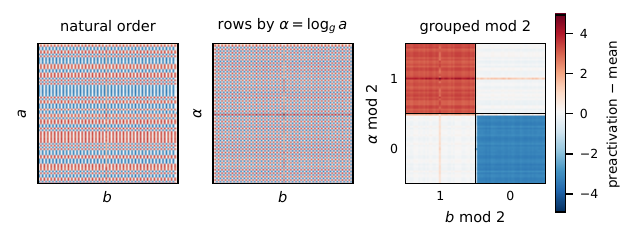}
\end{center}
\caption{One mod-$2$ neuron of $p = 83$, its preactivation over all $(p-1)^{2}$ inputs in three orders: natural $(a, b)$; rows reindexed by $\alpha = \log_g a$; rows and columns grouped by residue mod $2$. Grouped, it is four nearly flat blocks, so it depends on the inputs almost only through $\alpha \bmod 2$ and $b \bmod 2$ ($R^{2} = 0.96$).}
\label{fig:neuron}
\end{figure}

\textbf{Each neuron belongs to one stream.}
The CRT bands hold $0.96$ to $1.00$ of the neurons' spectral energy, against $0.12$ to $0.51$ in randomly initialized networks.
A neuron's $\alpha$ part and $b$ part choose the same stream for $0.86$ to $1.00$ of neurons.
This aligns with the single-frequency neurons that margin maximization predicts \citep{morwani2024feature}.
Within its stream, a neuron depends on the inputs only through the stream's residues $r_\alpha$ and $r_b$.
A fit on $r_\alpha$ and $r_b$ explains more variance than the same fit on random partitions of the inputs into $m$ classes (Appendix~\ref{app:neurons}).
Figure~\ref{fig:neuron} shows one mod-$2$ neuron in three orders;
the pattern emerges only when operand $a$ is reindexed and the activations are grouped.

\textbf{Each neuron is one harmonic of the stream logarithm.}
Fitting Equation~\ref{eq:template} with a single harmonic per operand gives a per-stream median $R^{2}$ of $0.88$ or above in $8$ of the $12$ prime streams,
against $0.10$ or less in randomly initialized networks (Appendix~\ref{app:neurons}).

\subsection{Each harmonic cluster is a torus}

\begin{figure}[h]
\begin{center}
\includegraphics[width=\textwidth]{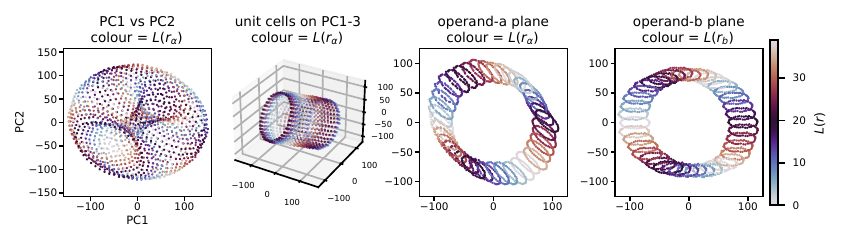}
\end{center}
\caption{The $j = 13$ cluster of the mod-$41$ stream of $p = 83$ seed 44 ($322$ neurons), one point per unit residue cell ($40 \times 40$).
Left: PC1-2 2D projection. Second: PC1 to PC3 3D projection. Both are coloured by $L(r_\alpha)$. Right two: the cells projected onto each operand's plane, found by fitting Equation~\ref{eq:torus}.}
\label{fig:torus}
\end{figure}

Following \citet{moisescupareja2026geometry}, we stack the preactivations of all neurons of one stream that share a harmonic $j$ into one matrix and run PCA on it.
If each neuron obeys Equation~\ref{eq:template}, the cluster's activations are a linear image of the torus coordinates
\begin{equation}
\mathbf{x}_C \;\approx\; \mathbf{c} + \mathbf{z} M, \qquad \mathbf{z} = (\cos\theta_\alpha, \sin\theta_\alpha, \cos\theta_b, \sin\theta_b),
\label{eq:torus}
\end{equation}
of rank $4$ when the neurons' phases are independent and rank $2$, a disc, when they are locked \citep[Theorem 4.1]{moisescupareja2026geometry}.
At $p = 83$, five of the six clusters need exactly 4 components for $99\%$ of their variance (Appendix~\ref{app:neurons}).
Fitting Equation~\ref{eq:torus} gives $R^{2} \geq 0.999$ and recovers each operand's plane (Figure~\ref{fig:torus}).
The two planes are $75^{\circ}$ to $87^{\circ}$ apart in five of the six clusters forming a torus,
while coinciding planes, such as the $1^{\circ}$ and $4^{\circ}$ of one mod-$13$ cluster of $p = 131$, form a disc (further in Appendix~\ref{app:neurons}).

A harmonic-$j$ neuron sees $L(r)$ only through $j\,L(r) \bmod (m-1)$, so each operand's circle is sampled at $s = (m-1)/\gcd(j, m-1)$ angles, and the torus at $s \times s$ points.
At $p = 83$ seed 44, the harmonic-$13$ cluster is sampled at $40 \times 40$ points, while the harmonic-$8$ cluster has only $5 \times 5$.

Persistent homology confirms the shape without assuming Equation~\ref{eq:torus}.
On the four dense tori of $p = 83$, the Vietoris-Rips persistence \citep{bauer2021ripser, tralie2018ripser} confirms the structure is a torus with Betti numbers $(1, 2, 1)$, with a coordinate shuffle as the null control \citep{gardner2022toroidal}.

\subsection{Rotating the torus}

Equation~\ref{eq:torus} gives each input a position on its cluster's torus.
We rotate operand $a$'s circle with a $2 \times 2$ rotation matrix and write the activation back:
\begin{equation}
(\cos\theta_\alpha, \sin\theta_\alpha) \;\to\; R(\Delta)\,(\cos\theta_\alpha, \sin\theta_\alpha), \qquad \Delta = \tfrac{2\pi j\, t}{m-1}, \qquad \mathbf{x}'_C = \mathbf{x}_C + (\mathbf{z}' - \mathbf{z}) M ,
\label{eq:rotation}
\end{equation}
in every harmonic cluster of stream $m$ at once, each by its own angle, leaving the part of the activation off the torus unchanged.
A turn of $t$ steps moves $L(r_\alpha)$ to $L(r_\alpha) + t$, which multiplies $r_\alpha$ by $\psi^{t}$, so the answer should become the CRT composite of $\psi^{t} r_\alpha r_b \bmod m$ with the unchanged residues of the other streams.

Figure~\ref{fig:rotation} shows both discrete and continuous rotation experiments.
In $p=83$, stream $m=41$, the model's behavior matches the prediction.
Appendix~\ref{app:rotation} presents the full result of the experiment.
This is a causal test of the torus.
Moving one operand along its circle changes the answer as the stream's product predicts, and turning the two operands in opposite directions leaves the answer unchanged.

\section{Inside a prime power: a filtration}
\label{sec:filtration}

Section~\ref{sec:neurons} establishes that the product inside a stream can be viewed as an addition in the stream logarithm.
Appendix~\ref{app:clock} further shows that this is in fact the Clock mechanism \citep{zhong2023clock}.
For prime-power components ($m = 4, 9, 16$), the stream logarithm is not applicable.
These components carry a structure of their own, which is a filtration by order.

Consider a prime-power component $m = \ell^{e}$.
Its irreducible representations (its characters) form a filtration \emph{dual} to the quotient tower
\begin{equation}
\mathbb{Z}/\ell^{e}\mathbb{Z} \twoheadrightarrow \mathbb{Z}/\ell^{e-1}\mathbb{Z} \twoheadrightarrow \cdots \twoheadrightarrow \mathbb{Z}/\ell\mathbb{Z}
\label{eq:filtration},
\end{equation}
so every character of a smaller quotient is also a character of the larger group.
The characters of component $m$ are indexed by its CRT frequencies, and the \emph{order} of the character at frequency $j\,(q/m)$ is $d = m / \gcd(j, m)$.

\begin{figure}[t]
\begin{center}
\includegraphics{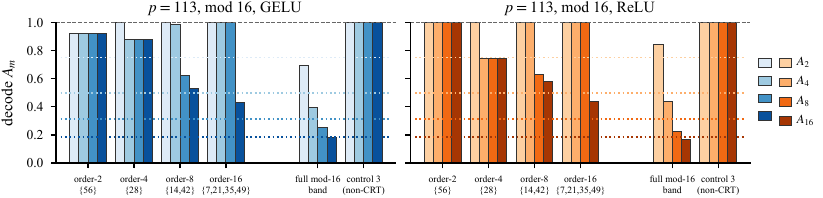}
\end{center}
\caption{Ablating each order of the mod-$16$ component of $p = 113$, in the GELU (left, blue) and the ReLU (right, orange) model; dotted lines are the baseline chance.
In the GELU model, ablating order $2$, $4$, $8$, $16$ brings their decode down to $0.920$, $0.876$, $0.622$, $0.428$, while the lower orders stay at $0.98$ or above.
The ReLU model gives the same staircase from order $4$ up; its order-$2$ level, a single direction, removes nothing measurable.
The mod-$9$ component of $p = 127$ is in Appendix~\ref{app:gelu113}.}
\label{fig:filt16}
\end{figure}

Take $p = 113$, where $q = 112 = 2^{4} \times 7$ and the CRT component $m = 16$ has the widest band in this paper.
Its eight predicted frequencies $j\,(q/16) = 7j$ split by order as:
\begin{equation}
\underbrace{\{56\}}_{\text{order } 2}, \qquad
\underbrace{\{28\}}_{\text{order } 4}, \qquad
\underbrace{\{14, 42\}}_{\text{order } 8}, \qquad
\underbrace{\{7, 21, 35, 49\}}_{\text{order } 16} .
\label{eq:levels16}
\end{equation}
To show the \emph{duality} above, we will ablate each order's frequencies.
Figure~\ref{fig:filt16} gives the result, and it is a staircase.
That means it supports our claim:
Destroying an order affects its own and higher orders' decodes while leaving the lower orders' virtually untouched.
The other supporting evidence is that the lower order ablations affect more decodes, but each to a lesser degree.
This is because the spans of orders $2$, $4$, $8$ and $16$ have dimensions $1$, $2$, $4$ and $8$.
The same staircase holds in a model with two prime-power streams, $p = 397$ (mod $4$ and mod $9$; Appendix~\ref{app:gelu113}).
A more technical mathematical discussion and the ablation results of other prime-power components are in Appendix~\ref{app:gelu113}.

\section{Training dynamics: the emergence of the bands}
\label{sec:dynamics}

\citet{nanda2023progress} describe grokking in three phases: memorization, circuit formation, and a cleanup in which weight decay removes the memorizing components.
Let the \emph{generalizing circuit} be the aggregated set of weights that the information flows through once the model has generalized, that is $W_E \rightarrow \mathrm{OV} \rightarrow \mathrm{MLP} \rightarrow W_U$.
As shown above, the CRT frequencies within a model are labeled frequencies across structures from the factorization of $q$ alone.
Section~\ref{sec:ev-causal} shows causally that the answer is computed on these frequencies.
If they are the generalizing circuit, then they should also be what weight decay preserves through the \emph{cleanup} phase of grokking.

\begin{figure}[t]
\begin{center}
\includegraphics[width=\textwidth]{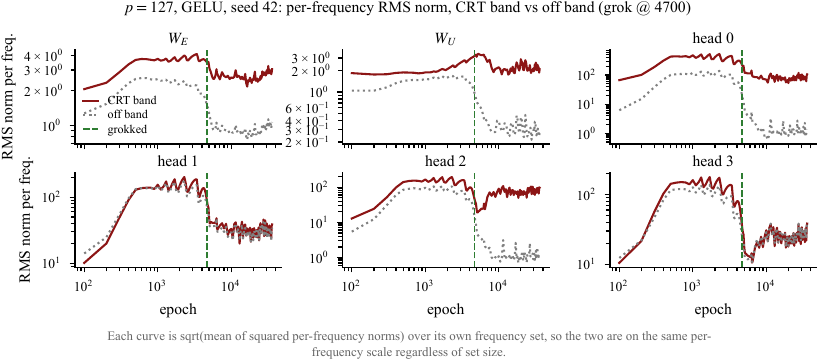}
\end{center}
\caption{
Weight-norms of CRT band vs off-band of model $p = 127$.
The CRT band's norms sit consistently higher than the off-band's in the structures that carry this circuit.
Heads 1 and 3 hover at parity throughout as they are the two this model does not use.
Other models are in Appendix~\ref{app:dynamics}.}
\label{fig:dynamics}
\end{figure}

Let the \emph{normalized-weight-norm} of the CRT circuit be defined as follows.
For each linear map of Section~\ref{sec:ev-weights} we place its rows in discrete-log order, take the Fourier transform along the token axis, and record the norm of each frequency component.
The normalized-weight-norm of a set of frequencies is the root-mean-square of those per-frequency norms.
Here, we are interested in the CRT frequency set (or \emph{on-band}) and its complement (or \emph{off-band}).
At initialization the two are equal: the on-band to off-band ratio is $1.00 \pm 0.03$ in every map over five random seeds.
For $p = 127$ (Figure~\ref{fig:dynamics}), $100$ epochs into training, the maps that carry the circuit already favour the bands.
Through grokking and the cleanup the separation grows, up to $7.8$ in $W_U$ and about $80$ in the two heads that carry the circuit (Table~\ref{tab:dyninit}).

\section{Discussion and Conclusion}
\label{sec:discussion}

This paper reverse engineered the mechanism that 1-layer transformers learn to compute $a^{b} \bmod p$:
The models interpret the task as $\gamma = \alpha b \bmod q$ and split it by the CRT into independent mod-$m_i$ streams.
Each stream computes its residue on its own band and its own neurons, and the unembedding recombines the residues.
Inside a prime stream, the neurons form tori in the stream logarithm and read out as a Clock, as in modular addition.
Inside a prime power, the characters follow the order filtration.

The model relies on three isomorphisms.
The first is the group isomorphism $\log_g \colon ((\mathbb{Z}/p\mathbb{Z})^{*}, \times) \to (\mathbb{Z}/q\mathbb{Z}, +)$, the discrete-logarithm reindexing of \citet{doshi2024grokking} and \citet{nguyen2026discretelogclock}.
This turns $a^{b} = g^{\alpha b}$ into the product $\alpha b$ in the ring $\mathbb{Z}/q\mathbb{Z}$.
Second, the CRT provides the ring isomorphism $\mathbb{Z}/q\mathbb{Z} \cong \prod_i \mathbb{Z}/m_i\mathbb{Z}$, $\gamma \mapsto (\gamma \bmod m_i)_i$, which splits the product into the streams.
Prior works also found the CRT in networks, albeit for modular addition \citep{mccracken2025universal, mccracken2026elementary}.
Finally, for a prime $m$, the stream logarithm $L = \log_\psi \colon ((\mathbb{Z}/m\mathbb{Z})^{*}, \times) \to (\mathbb{Z}/(m-1)\mathbb{Z}, +)$ turns the product inside the stream into a sum using the same technique as the first.

\textbf{Limitations.}
We do not analyze the query-key circuit, which routes the operands to the answer position.
How $W_E$ comes to be ordered by the discrete logarithm also remains open.
Inside a prime power, we identify the characters the model uses but not the algorithm that computes them.
All models share one training recipe and no width above $512$, and two of the three trajectories in Section~\ref{sec:dynamics} are GELU while the analysis set is ReLU.
Our results cover 1-layer transformers.
The first logarithm needs a cyclic group, so the analysis extends to a composite modulus $n$ only when $(\mathbb{Z}/n\mathbb{Z})^{*}$ is cyclic, that is, $n = 2, 4, \ell^{k}$ or $2\ell^{k}$ with $\ell$ an odd prime.

The bands follow from factoring $q$, and each carries an arithmetic label.
Therefore, every causal intervention, every rotation and the emergence of the bands during training come with a prediction stated before any weight is inspected.

\subsection*{AI use statement}

Generative AI is used extensively throughout this project.
It is used for research ideation and execution; retrieval and discovery of related works; aid in producing the first draft of this paper and polish writing.
The authors ideate the original idea and direct the research; check the code quality and its result; read and confirm references' correctness.
The authors confirm that there is no plagiarism as all research directions are human-ideated, the used methods are public and well-established, the borrowed ideas are referenced.
Most importantly, the final draft of the paper is human-written by the authors as all steps and experiments are vetted and checked again.
We take responsibility for the final content of this work, including text, claims or artifacts produced with the aid of generative AI.

\subsection*{Reproducibility statement}

The entire project code can be found anonymously at
\url{https://osf.io/fcw4a/?view_only=9c3df3f0a3184a9093d802bca1f7d5b8}, together with the model
weights and the cached intermediate results.
Every figure and table in this paper regenerates from those cached results with no model download.
The code responsible for training the models is also provided.
However, the original models are trained on Apple's MPS, which is notable for its indeterministic behavior.
Given the exact same seed, a newly trained model may not be exactly the same as the one used in this paper.

\bibliography{references}
\bibliographystyle{iclr2027_conference}

\appendix
\raggedbottom

\section{Extended related work}
\label{app:relatedext}

\textbf{Modular addition.}
\citet{nanda2023progress} reverse engineer a 1-layer transformer on $a + b \bmod 113$.
They found that the embedding and unembedding concentrate on a few key frequencies, and these are different between seeds.
Then they found that the MLP adds the inputs through trigonometric identities and most neurons are well approximated by a single frequency.
\citet{zhong2023clock} show that the same task yields a Clock or a Pizza depending on architecture.
\citet{gromov2023grokking} gives analytic weights for a two-layer network, whose first-layer preactivation is one sinusoid per operand.
\citet{morwani2024feature} show that margin maximization alone selects single-frequency neurons, the theoretical counterpart of our single-stream neurons, and \citet{mohamadi2024grok} and \citet{he2026mechanism} explain why grokking happens on this task.
\citet{mccracken2025universal} model first-layer neurons as sinusoids on approximate cosets and propose an approximate CRT across architectures.
\citet{moisescupareja2026geometry} stack the neurons of one frequency into a preactivation matrix, prove that it is a torus or a disc depending on how the phases are coupled, and use persistent homology to test it.
Section~\ref{sec:neurons} applies their construction inside each CRT stream and adds a causal test, the rotation.

\textbf{Groups and other modular tasks.}
\citet{chughtai2023toy} explain group composition through irreducible representations, and \citet{stander2024grokking} find coset circuits on permutation groups.
That disagreement is specific to non-abelian groups; our exponent ring is abelian.
\citet{wu2025towards} unify group-operation networks under approximate equivariance with verified accuracy bounds, and \citet{kvinge2026small} probe which group structure narrow models learn; \citet{he2026spectral} prove that gradient flow on group composition selects irreducible representations without preferring any order.
Inside a prime power, the computation of our models follows the order filtration (Section~\ref{sec:filtration}).
\citet{furuta2024interpreting} interpret grokked transformers on modular polynomials and find dense spectra for multiplication; \citet{doshi2024grokking} observe that reshuffling by the logarithmic map turns multiplication into addition and classify which modular polynomials are learnable.
\citet{chen2026beyond} study multiplication over square-free composite moduli, where zero divisors partition the inputs into classes by $\gcd$ and local characters explain the logits.
Our streams include prime powers, which fall outside their square-free setting.

\textbf{The CRT and divide-and-conquer.}
\citet{mccracken2026elementary} find that networks trained on addition over elementary abelian and homocyclic groups implement a multidimensional CRT, factoring composite moduli per prime.
\citet{wei2026dihedral} show that networks divide and conquer dihedral multiplication over Cayley graphs, and \citet{hilgert2026toward} extend this view to Schreier coset graphs on alternating groups.

\textbf{Exponentiation and the logarithm.}
\citet{africa2025learning} learn $a^{b} \bmod c$ across moduli supplied as input and analyze the model with PCA and activation patching.
\citet{nguyen2026discretelogclock} reindexes modular multiplication by the discrete logarithm and finds a Clock there, with a preliminary two-layer exponentiation model.

\textbf{Methods.}
Probing follows \citet{alain2016understanding} and \citet{belinkov2022probing}, with controls in the spirit of \citet{hewitt2019designing}.
The CRT-counterfactual patching and the stream swaps follow \citet{geiger2021causal, geiger2024finding} and the patching conventions of \citet{heimersheim2024use} and \citet{wang2023interpretability}.
Rotation on a torus generalizes the circle replacement of \citet{engels2025not}.
Persistent homology uses Ripser \citep{bauer2021ripser, tralie2018ripser}, as in the grid-cell analysis of \citet{gardner2022toroidal}.

\section{Preliminaries and setup}
\label{app:setup}

\textbf{Task.}
We fix a prime modulus $p$ and train on the full table of $a^{b} \bmod p$ for $a, b \in \{1, \ldots, p-1\}$, which is $(p-1)^{2}$ input pairs.
The value $0$ is excluded: it is not in the multiplicative group and has no discrete logarithm.
A single example is the token sequence $[a, b, =]$ with a dedicated token for $=$, and the answer is read from the logits at the third position over the $p-1$ candidate values.

\textbf{Model.}
All models analyzed here are 1-layer decoder-only transformers in the style of \citet{nanda2023progress}, implemented with TransformerLens: $4$ attention heads, $d_{\mathrm{model}} = 512$, $d_{\mathrm{head}} = 128$, $d_{\mathrm{mlp}} = 512$, no LayerNorm, and all biases frozen at initialization.
Removing LayerNorm keeps the residual stream a plain sum of the attention output, the MLP output and the skip, which is what lets an intervention on the MLP output be read as an intervention on one additive term.

\textbf{Training.}
AdamW with learning rate $10^{-3}$, weight decay $1.0$, $\beta = (0.9, 0.98)$, full-batch, on a random $60\%$ of the pairs.
We call a model grokked when it reaches $100\%$ accuracy on all $(p-1)^{2}$ pairs, not on the held-out split alone.
Appendix~\ref{app:models} lists every model we trained and whether it grokked.

\textbf{The analysis set.}
The nine models used throughout are ReLU models at three primes with three seeds each: $p = 83$ (seeds 44, 45, 46), $p = 127$ (43, 45, 46) and $p = 131$ (17, 67, 69).
These three primes were chosen for the arithmetic of $q = p-1$ rather than for their behaviour: $82 = 2 \times 41$ is the minimal two-component case, $130 = 2 \times 5 \times 13$ is square-free with three components, and $126 = 2 \times 3^{2} \times 7$ carries the prime power.
A fourth prime, $p = 113$ with $q = 112 = 2^{4} \times 7$, is used only for the four-level power-of-two filtration, in both a ReLU and a GELU model.
Every model reported is at $100.00\%$ on all pairs at the checkpoint analyzed.

\textbf{Snapshots.}
Training snapshots were kept for one trajectory per prime: $p = 83$ ReLU seed 44 (169 snapshots), $p = 127$ GELU seed 42 (124) and $p = 131$ GELU seed 17 (99).
Only the $p = 83$ trajectory shares an activation function with the analysis set; the dynamics section states this where it matters.

\textbf{Determinism.}
Training and analysis ran on Apple MPS, whose reductions are not bitwise deterministic, so exact replication of a given seed's trajectory is not guaranteed.
The qualitative results reported here reproduce across seeds and primes.

\section{The primes and models we assess}
\label{app:models}

Table~\ref{tab:components} gives the CRT components and bands of every prime analyzed in this paper.
Table~\ref{tab:models} lists every 1-layer model we trained ($d_{\mathrm{model}} = d_{\mathrm{mlp}} = 512$), grouped by prime and activation function.

\begin{table}[H]
\caption{The CRT components of every prime analyzed in this paper, and the Fourier band
each component occupies. Every entry follows from the factorization of $q = p-1$; no model
weight is involved.}
\label{tab:components}
\begin{center}
\begin{tabular}{llll}
\hline
$p$ & $q = p-1$ & component $m_i$ & band $\{\,j\,(q/m_i)\,\}$ \\
\hline
$83$  & $82 = 2 \times 41$        & $2$  & $41$ \\
      &                           & $41$ & $2, 4, 6, \ldots, 40$ \\
\hline
$113$ & $112 = 2^{4} \times 7$   & $16$ & $7, 14, 21, \ldots, 56$ \\
      &                           & $7$  & $16, 32, 48$ \\
\hline
$127$ & $126 = 2 \times 3^{2} \times 7$ & $2$  & $63$ \\
      &                           & $9$  & $14, 28, 42, 56$ \\
      &                           & $7$  & $18, 36, 54$ \\
\hline
$131$ & $130 = 2 \times 5 \times 13$ & $2$  & $65$ \\
      &                           & $5$  & $26, 52$ \\
      &                           & $13$ & $10, 20, 30, 40, 50, 60$ \\
\hline
$211$ & $210 = 2 \times 3 \times 5 \times 7$ & $2$ & $105$ \\
      &                           & $3$  & $70$ \\
      &                           & $5$  & $42, 84$ \\
      &                           & $7$  & $30, 60, 90$ \\
\hline
$397$ & $396 = 2^{2} \times 3^{2} \times 11$ & $4$ & $99, 198$ \\
      &                           & $9$  & $44, 88, 132, 176$ \\
      &                           & $11$ & $36, 72, 108, 144, 180$ \\
\hline
\end{tabular}
\end{center}
\end{table}

\begin{table}[H]
\caption{Every 1-layer model we trained, grouped by prime and activation function. For the models that did not grok, the accuracy on all pairs when training stopped.}
\label{tab:models}
\begin{center}
\small
\begin{tabular}{rlll}
\hline
$p$ & act. & grokked (seeds) & did not grok (seed: accuracy) \\
\hline
$47$  & ReLU & 42 & \\
      & GELU & 42 & \\
$59$  & ReLU & 44 & 17: $99.76\%$; 42: $74.76\%$ \\
      & GELU & 42 & \\
$83$  & ReLU & 44, 45, 46 & 17: $98.50\%$; 47: $99.75\%$ \\
      & GELU & 42 & \\
$107$ & ReLU & 44 & \\
      & GELU & 42 & \\
$113$ & ReLU & 43 & \\
      & GELU & 42 & \\
$127$ & ReLU & 43, 45, 46 & \\
      & GELU & 42 & \\
$131$ & ReLU & 17, 67, 69 & 42: $99.99\%$; 43: $99.94\%$; 45: $99.77\%$ \\
      & GELU & 17 & 42: $99.99\%$ \\
$211$ & ReLU & 42, 44, 46, 47 & 43: $99.96\%$; 45: $99.98\%$ \\
$397$ & ReLU & 42 & 43: $99.92\%$; 44: $99.97\%$; 45: $99.87\%$; 46: $50.1\%$; 47: $99.99\%$ \\
\hline
\end{tabular}
\end{center}
\end{table}

\section{Methods}
\label{app:methods}

\textbf{Reindexing by the discrete logarithm.}
A token-indexed map has one row per token value $t \in \{1, \ldots, p-1\}$: the rows of $W_E$, the columns of $W_U$, the rows of $W_{\mathrm{neur}}^{(h)}$.
The rows of the token $=$ and of the unused value $0$ are dropped.
The \emph{discrete-log order} places at row $\alpha$ the token $g^{\alpha} \bmod p$, for $\alpha = 0, \ldots, q-1$.
The \emph{natural order} places at row $\beta$ the token $b$ with $b \equiv \beta \pmod{q}$, so the token $q$ sits at row $0$.
A \emph{random order} is a uniformly random permutation of the $p-1$ tokens.
The neuron analysis indexes the inputs the same way: $\alpha = \log_g a$ in discrete-log order and $\beta = b \bmod q$ in natural order.

\textbf{The character basis and the bands.}
The characters of the cyclic group $\mathbb{Z}/q\mathbb{Z}$ are $\chi_k(x) = \exp(2\pi i k x / q)$ for $k = 0, \ldots, q-1$; they form an orthonormal basis of the functions on $\mathbb{Z}/q\mathbb{Z}$, and we call $k$ a frequency.
A function of $\gamma \bmod m$ has period $m$, so its expansion contains $\chi_k$ only when $\exp(2\pi i k m / q) = 1$, that is, when $k$ is a multiple of $q/m$.
Discarding the constant and pairing $k$ with $q-k$ gives the band $F_m$ of Equation~\ref{eq:band}.
Because the $m_i$ are pairwise coprime, a frequency cannot be a multiple of $q/m_i$ and of $q/m_j$ for $i \neq j$ unless it is $0 \bmod q$, so the bands are disjoint.

\textbf{Per-frequency norm, prominence and nulls.}
For a reordered map $M$ ($q$ rows) we project the rows onto the real basis $\{1, \cos(2\pi k x/q), \sin(2\pi k x/q)\}$, each basis vector normalized to unit length, and record for each $k = 1, \ldots, \lfloor q/2 \rfloor$ the combined norm $\sqrt{\lVert c_k \rVert^{2} + \lVert s_k \rVert^{2}}$ of the cosine and sine projections, each a vector over the model dimension.
At the Nyquist frequency $q/2$ the sine vanishes and only the cosine counts.
For an activation (Section~\ref{sec:ev-spectrum}) the projection is over the inputs instead: after mean-centering over all $(p-1)^{2}$ inputs, $c_k$ and $s_k$ are the means of the activation times $\cos(2\pi k \gamma/q)$ and $\sin(2\pi k \gamma/q)$, so each value of $\gamma$ is weighted by how often it occurs.
The CRT prominence is the mean of the per-frequency norms on the CRT-predicted set divided by their mean on the rest, and the Gini coefficient is computed over the $\lfloor q/2 \rfloor$ norms.
Two nulls calibrate the prominence: $200$ random token orders (Appendix~\ref{app:permnull}) and $2{,}000$ random frequency sets of the same size as the CRT set (Appendix~\ref{app:checks}).

\textbf{Band bases and the control band.}
For component $m$ the intervention basis $U$ is an orthonormal basis of the span of the mean-centered columns $\cos(2\pi k\gamma/q)$ and $\sin(2\pi k\gamma/q)$ over the inputs, $k \in F_m$, so its rank is $2\lvert F_m \rvert$, or one less when $F_m$ contains the Nyquist frequency.
For a control modulus $c$, the smallest prime not dividing $q$, the columns are $\cos(2\pi j \gamma/c)$ and $\sin(2\pi j \gamma/c)$ for $j = 1, \ldots, \lfloor c/2 \rfloor$: functions of $\gamma$ with period $c$, rank $2\lfloor c/2 \rfloor$.
Since $c \nmid q$ they are not characters of $\mathbb{Z}/q\mathbb{Z}$, so no stream can use them, which is what makes them a control.

\textbf{Probes.}
A probe for component $m$ is a single affine layer with $m$ output classes, trained by cross-entropy with Adam (learning rate $10^{-2}$) for $500$ full-batch steps; the label of an input is its residue $\gamma \bmod m$.
Every probe uses the model's own $60/40$ training split; for the snapshot trajectories the split is recovered from the train and test losses stored in the snapshots.
The control-modulus probes are trained the same way.

\section{Residual stream positions}
\label{app:residual}

\begin{figure}[H]
\begin{center}
\includegraphics[width=\textwidth]{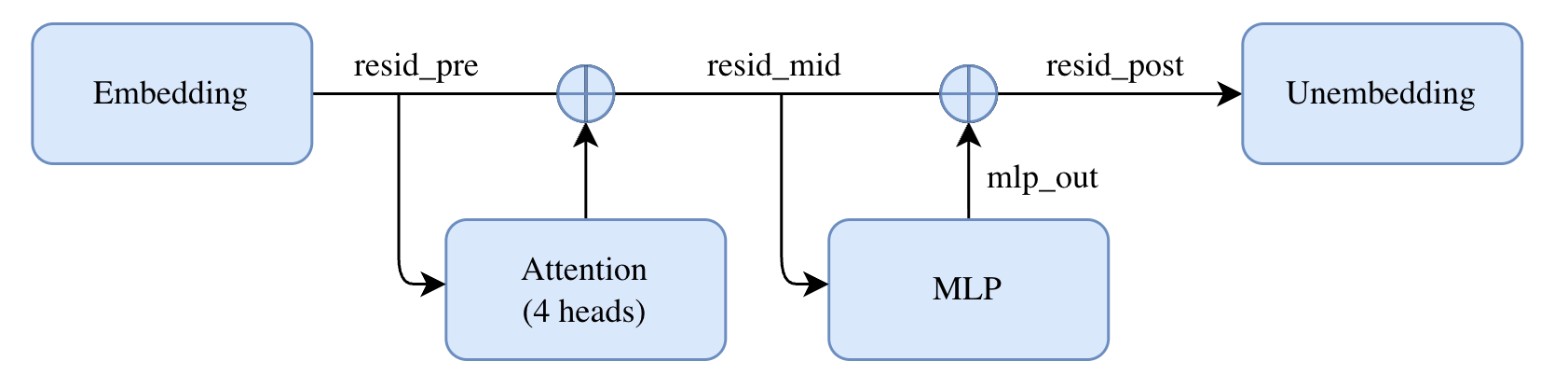}
\end{center}
\caption{Residual stream positions of interest in the transformer architecture}
\label{fig:residual}
\end{figure}

Figure~\ref{fig:residual} marks the two positions we probe: \texttt{resid\_mid}, after attention, and \texttt{resid\_post}, after the MLP and right before the unembedding.

\section{CRT component decode baseline chance}
\label{app:baselinechance}

For a sum the residue would be uniform: if $\alpha$ is uniform on $\mathbb{Z}/m\mathbb{Z}$ then so is $\alpha + b$ for any independent $b$, which is why $1/m$ is the correct reference on modular addition.
A product is not uniform, because $\gamma \equiv 0$ whenever \emph{either} factor is divisible by $m$.
The clearest case is $m = 2$, where $\alpha b$ is odd only if $\alpha$ and $b$ are both odd.
A model that has lost the mechanism to compute $\gamma \bmod 2$ gives the answer $0$ $3/4$ of the time and be correct.
This is because $0$ has a chance of $3/4$ and is the mode of this distribution and is the \emph{majority residue} of $\gamma \bmod 2$.

Take $p = 83$ as an example.
Exactly $41$ of the $82$ values of $\alpha$ are odd, and likewise for $b$, so
\begin{equation}
\Pr[\,\gamma \text{ odd}\,] \;=\; \frac{41 \times 41}{82^{2}} \;=\; \frac{1681}{6724} \;=\; \frac{1}{4},
\qquad\qquad
\Pr[\,\gamma \text{ even}\,] \;=\; \frac{3}{4} .
\label{eq:mod2floor}
\end{equation}

The general statement follows from the $\ell$-adic valuation $v_{\ell}$:
Every CRT component is a prime power $m = \ell^{e}$ dividing $q$, and $\log_g$ is a bijection onto $\mathbb{Z}/q\mathbb{Z}$, while $b$ runs over a complete residue system modulo $q$.
Therefore, $\alpha \bmod m$ and $b \bmod m$ are independent and uniform on $\mathbb{Z}/m\mathbb{Z}$.
Their product vanishes exactly when the two valuations sum to at least $e$.
Counting the pairs by valuation gives the whole distribution: for a residue $r \neq 0$ with $j = v_{\ell}(r) < e$,
\begin{equation}
\Pr[\,\gamma \equiv 0\,] \;=\; \frac{\ell + e\,(\ell-1)}{\ell^{\,e+1}},
\qquad\qquad
\Pr[\,\gamma \equiv r\,] \;=\; \frac{(j+1)(\ell-1)}{\ell^{\,e+1}} .
\label{eq:floor}
\end{equation}
The first expression always exceeds the second, so the modal residue is $r = 0$ and the baseline chance of $A_m$ is the left-hand quantity.
Setting $e = 1$ recovers $(2m-1)/m^{2}$ for a prime component, and $\ell = 2$, $e = 1$ recovers the three quarters of Equation~\ref{eq:mod2floor}.

To summarize, the distribution of $\gamma \bmod m$ is not uniform, and its majority residue is $0$, because $\alpha$ is uniform, $b$ is independent of it, and their interaction is a modular product.
The majority-residue rate is the accuracy of always answering residue $0$ for component $m$, the highest accuracy available without information about $\gamma \bmod m$.
It is the reference for every test that decodes the model's answer and the dotted line on every probe plot.
Table~\ref{tab:floor} evaluates it for every component in this paper; Appendix~\ref{app:anomalies} discusses the components that land below it.

\begin{table}[H]
\caption{The baseline chance of the per-component decode $A_m$, from Equation~\ref{eq:floor}.}
\label{tab:floor}
\begin{center}
\small
\setlength{\tabcolsep}{5pt}
\begin{tabular}{lcccccccccc}
\hline
component $m$   & $2$   & $3$ & $4$   & $5$   & $7$   & $8$   & $9$   & $13$  & $16$  & $41$  \\
\hline
baseline chance & $0.750$ & $0.556$ & $0.500$ & $0.360$ & $0.265$ & $0.312$ & $0.259$ & $0.148$ & $0.188$ & $0.048$ \\
\hline
\end{tabular}
\end{center}
\end{table}

\section{All nine models}
\label{app:allmodels}

Table~\ref{tab:prominence} gives the CRT prominence of every token-indexed map for all nine
grokked ReLU models, under the discrete-log order and under one random token permutation.
Table~\ref{tab:causal} gives the full necessity and sufficiency results per component.
Table~\ref{tab:filtration} gives the per-level filtration ablations, including the GELU model at $p = 113$.

\begin{table}[H]
\caption{All nine grokked ReLU models. Columns 2 to 5 are the CRT prominence, the mean per-frequency norm on the CRT-predicted frequencies divided by the mean off them. Columns 6 to 9 are the Gini coefficient of the same spectrum, which measures how concentrated it is overall rather than where the energy sits. ``log'' places the rows in discrete-log order, ``perm'' in one random token permutation. ``best head'' is the largest per-head OV prominence, and the last column is the prominence of the Layer-0 MLP output's dependence on $\gamma$. Note that the Gini values are far below what a spectrum supported only on the CRT set would give ($0.49$ for $p=83$, $0.87$ for $p=127$, $0.86$ for $p=131$): the energy is preferentially on the predicted frequencies, but the spectra are not sparse in absolute terms.}
\label{tab:prominence}
\begin{center}
\footnotesize
\begin{tabular}{lcccccccccc}
\hline
 & \multicolumn{4}{c}{CRT prominence} & \multicolumn{4}{c}{Gini} & & \\ \cline{2-5} \cline{6-9}
model & $W_E$ & perm & $W_U$ & perm & $W_E$ & perm & $W_U$ & perm & best head & MLP out \\
\hline
p83 seed 44 & 1.62 & 0.98 & 4.00 & 1.02 & 0.173 & 0.073 & 0.322 & 0.083 & 35.19 & 1.91 \\
p83 seed 45 & 1.59 & 0.97 & 1.95 & 1.00 & 0.152 & 0.082 & 0.180 & 0.061 & 70.21 & 1.99 \\
p83 seed 46 & 1.71 & 0.94 & 2.99 & 0.93 & 0.176 & 0.087 & 0.266 & 0.084 & 28.41 & 2.03 \\
p127 seed 43 & 2.37 & 1.02 & 3.10 & 1.01 & 0.173 & 0.050 & 0.239 & 0.045 & 13.23 & 5.06 \\
p127 seed 45 & 2.52 & 1.05 & 5.40 & 0.99 & 0.207 & 0.060 & 0.386 & 0.068 & 7.97 & 4.64 \\
p127 seed 46 & 2.53 & 0.99 & 4.00 & 1.02 & 0.195 & 0.053 & 0.338 & 0.055 & 16.53 & 4.39 \\
p131 seed 17 & 2.57 & 0.99 & 5.36 & 0.92 & 0.219 & 0.067 & 0.404 & 0.078 & 27.56 & 4.62 \\
p131 seed 67 & 2.27 & 1.05 & 3.89 & 1.00 & 0.188 & 0.058 & 0.397 & 0.086 & 10.04 & 4.71 \\
p131 seed 69 & 2.12 & 1.02 & 3.41 & 1.02 & 0.169 & 0.050 & 0.304 & 0.064 & 9.97 & 4.45 \\
\hline
\end{tabular}
\end{center}
\end{table}

\begin{table}[H]
\caption{Necessity and sufficiency, per component, for all nine models. ``ablate $F_m$'' is $A_m$ after its own band is removed; ``chance'' is the majority-residue rate of $\gamma \bmod m$, not $1/m$. ``worst off-diag.'' is the smallest $A_m$ observed when some OTHER band is removed (higher is better). ``patch $F_m$'' is the fraction of inputs whose residue mod $m$ followed the counterfactual source. ``control row'' is $A_m$ when a non-CRT band is removed.}
\label{tab:causal}
\begin{center}
\small
\begin{tabular}{llcccccc}
\hline
model & $m$ & chance & ablate $F_m$ & worst off-diag. & patch $F_m$ & control row \\
\hline
p83 seed 44 & 2 & 0.750 & 0.749 & 1.000 & 1.000 & 1.000 \\
 & 41 & 0.048 & 0.022 & 1.000 & 0.992 & 1.000 \\
p83 seed 45 & 2 & 0.750 & 0.750 & 1.000 & 1.000 & 1.000 \\
 & 41 & 0.048 & 0.048 & 1.000 & 0.997 & 1.000 \\
p83 seed 46 & 2 & 0.750 & 0.751 & 0.960 & 0.998 & 1.000 \\
 & 41 & 0.048 & 0.047 & 1.000 & 0.969 & 1.000 \\
p127 seed 43 & 2 & 0.750 & 0.750 & 1.000 & 0.991 & 1.000 \\
 & 9 & 0.259 & 0.132 & 0.997 & 0.912 & 1.000 \\
 & 7 & 0.265 & 0.277 & 1.000 & 0.979 & 1.000 \\
p127 seed 45 & 2 & 0.750 & 0.750 & 0.998 & 0.991 & 1.000 \\
 & 9 & 0.259 & 0.080 & 0.985 & 0.942 & 1.000 \\
 & 7 & 0.265 & 0.190 & 1.000 & 0.950 & 1.000 \\
p127 seed 46 & 2 & 0.750 & 0.763 & 1.000 & 0.988 & 1.000 \\
 & 9 & 0.259 & 0.156 & 0.971 & 0.867 & 0.998 \\
 & 7 & 0.265 & 0.286 & 0.996 & 0.925 & 1.000 \\
p131 seed 17 & 2 & 0.750 & 0.750 & 1.000 & 0.844 & 1.000 \\
 & 5 & 0.360 & 0.357 & 0.997 & 0.999 & 1.000 \\
 & 13 & 0.148 & 0.144 & 1.000 & 1.000 & 1.000 \\
p131 seed 67 & 2 & 0.750 & 0.750 & 1.000 & 1.000 & 1.000 \\
 & 5 & 0.360 & 0.840 & 0.980 & 0.762 & 1.000 \\
 & 13 & 0.148 & 0.170 & 1.000 & 0.997 & 1.000 \\
p131 seed 69 & 2 & 0.750 & 0.750 & 1.000 & 1.000 & 1.000 \\
 & 5 & 0.360 & 0.546 & 1.000 & 0.946 & 1.000 \\
 & 13 & 0.148 & 0.231 & 1.000 & 0.988 & 1.000 \\
\hline
\end{tabular}
\end{center}
\end{table}

\begin{table}[H]
\caption{Prime-power filtration: per-order ablation. Columns are the decoded moduli in the order given in the text ($3, 9$ for p127; $2, 4, 8, 16$ for p113). ``rank'' is the number of real directions the ablated band spans over the batch.}
\label{tab:filtration}
\begin{center}
\small
\begin{tabular}{llccccc}
\hline
model & ablated order & rank & $A$ col 1 & $A$ col 2 & $A$ col 3 & $A$ col 4 \\
\hline
p127 s43 & order-3 {42} & 2 & 0.773 & 0.773 &  &  \\
 & order-9 {14,28,56} & 6 & 1.000 & 0.157 &  &  \\
 & full mod-9 band & 8 & 0.559 & 0.132 &  &  \\
 & control 5 (non-CRT) & 4 & 1.000 & 1.000 &  &  \\
p127 s45 & order-3 {42} & 2 & 0.778 & 0.778 &  &  \\
 & order-9 {14,28,56} & 6 & 1.000 & 0.255 &  &  \\
 & full mod-9 band & 8 & 0.580 & 0.080 &  &  \\
 & control 5 (non-CRT) & 4 & 1.000 & 1.000 &  &  \\
p127 s46 & order-3 {42} & 2 & 0.718 & 0.718 &  &  \\
 & order-9 {14,28,56} & 6 & 0.938 & 0.308 &  &  \\
 & full mod-9 band & 8 & 0.502 & 0.156 &  &  \\
 & control 5 (non-CRT) & 4 & 1.000 & 0.998 &  &  \\
p113 relu & order-2 {56} & 1 & 1.000 & 1.000 & 1.000 & 0.999 \\
 & order-4 {28} & 2 & 0.997 & 0.745 & 0.741 & 0.741 \\
 & order-8 {14,42} & 4 & 1.000 & 1.000 & 0.633 & 0.583 \\
 & order-16 {7,21,35,49} & 8 & 1.000 & 1.000 & 0.998 & 0.442 \\
 & full mod-16 band & 15 & 0.842 & 0.440 & 0.222 & 0.165 \\
 & control 3 (non-CRT) & 2 & 1.000 & 1.000 & 1.000 & 1.000 \\
p113 gelu & order-2 {56} & 1 & 0.920 & 0.920 & 0.920 & 0.920 \\
 & order-4 {28} & 2 & 1.000 & 0.876 & 0.876 & 0.876 \\
 & order-8 {14,42} & 4 & 0.999 & 0.983 & 0.622 & 0.528 \\
 & order-16 {7,21,35,49} & 8 & 1.000 & 0.999 & 0.999 & 0.428 \\
 & full mod-16 band & 15 & 0.696 & 0.393 & 0.256 & 0.184 \\
 & control 3 (non-CRT) & 2 & 1.000 & 1.000 & 1.000 & 1.000 \\
\hline
\end{tabular}
\end{center}
\end{table}

\section{Weight spectra at the other primes}
\label{app:spectra}

\begin{figure}[H]
\begin{center}
\includegraphics[width=\textwidth]{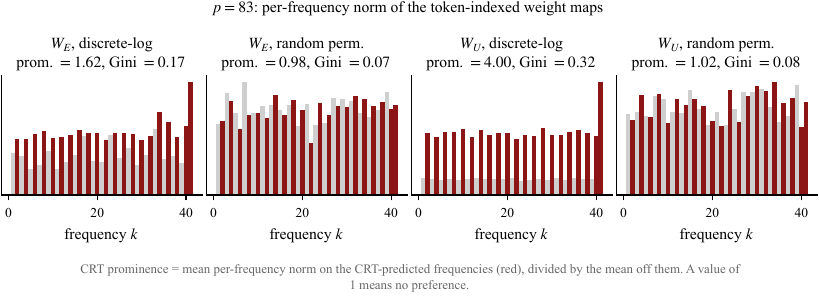}
\end{center}
\caption{$p = 83$: per-frequency norm of $W_E$ and $W_U$, discrete-log order against one random
token permutation. Note that for this prime the CRT-predicted set is $21$ of $41$ frequencies,
which caps how large a prominence ratio can be.}
\label{fig:spectrum83}
\end{figure}

\begin{figure}[H]
\begin{center}
\includegraphics[width=\textwidth]{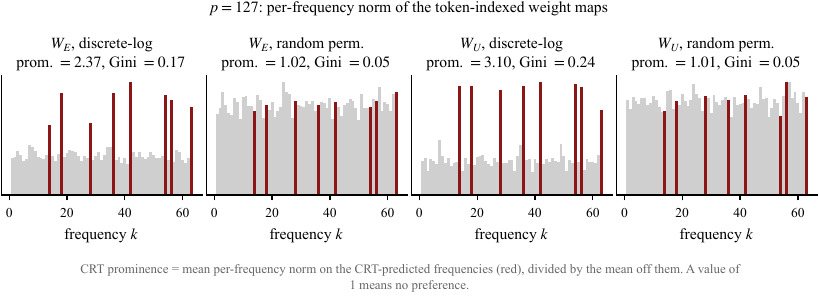}
\end{center}
\caption{$p = 127$: per-frequency norm of $W_E$ and $W_U$, discrete-log order against one random
token permutation.}
\label{fig:spectrum127}
\end{figure}

\begin{figure}[H]
\begin{center}
\includegraphics[width=\textwidth]{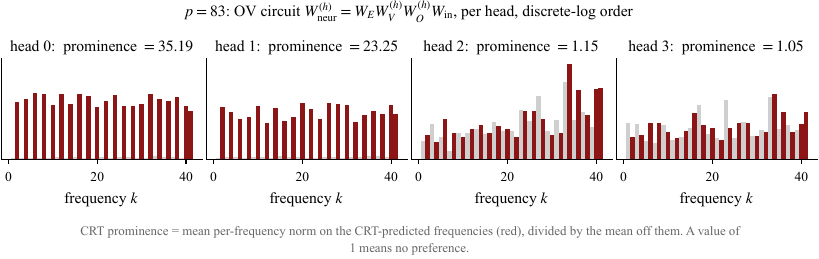}
\end{center}
\caption{$p = 83$: the four OV circuits read separately.}
\label{fig:heads83}
\end{figure}

\begin{figure}[H]
\begin{center}
\includegraphics[width=\textwidth]{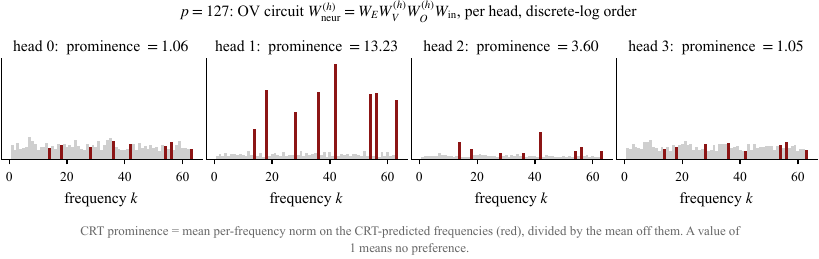}
\end{center}
\caption{$p = 127$: the four OV circuits read separately.}
\label{fig:heads127}
\end{figure}

\section{Grokking curves and the other probe trajectories}
\label{app:probes}

\begin{figure}[H]
\begin{center}
\includegraphics[width=\textwidth]{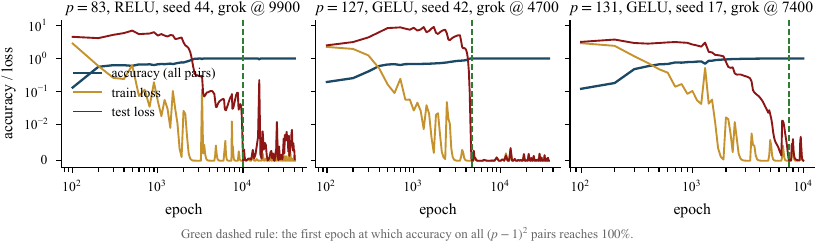}
\end{center}
\caption{The three snapshot trajectories. Only the $p = 83$ model uses ReLU.}
\label{fig:grokking}
\end{figure}

\begin{figure}[H]
\begin{center}
\includegraphics[width=\textwidth]{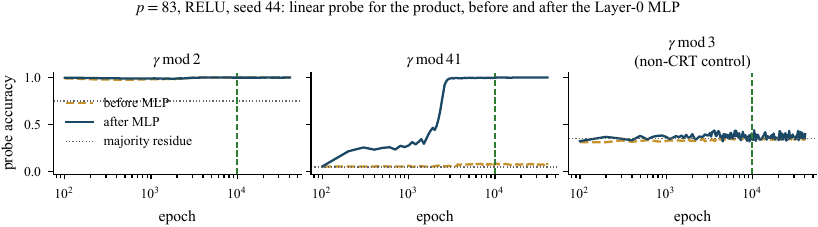}
\end{center}
\caption{$p = 83$ ReLU: probe for $\gamma \bmod m$ before and after the Layer-0 MLP over
training.}
\label{fig:probes83}
\end{figure}

\begin{figure}[H]
\begin{center}
\includegraphics[width=\textwidth]{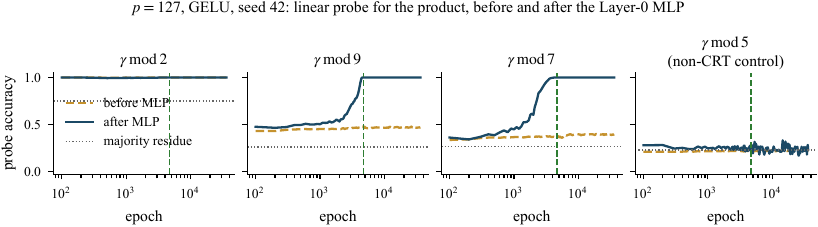}
\end{center}
\caption{$p = 127$ GELU: probe for $\gamma \bmod m$ before and after the Layer-0 MLP over
training. The $p = 131$ trajectory is Figure~\ref{fig:probes}.}
\label{fig:probes127}
\end{figure}

\section{The mod-$2$ stream is readable before the MLP}
\label{app:mod2}
The mod-$2$ stream's probe reads near $1$ before the MLP as well as after, throughout training and in every model.
Across the three trajectories the pre-MLP reading stays in $[0.975, 1.000]$ for $p = 83$, $[0.996, 1.000]$ for $p = 127$ and $[0.992, 1.000]$ for $p = 131$, against a baseline chance of $0.750$ (Figure~\ref{fig:probes}, Appendix~\ref{app:probes}).
This is expected, and it is a property of the probe rather than of the model.

Since $\gamma$ is odd exactly when $\alpha$ and $b$ are both odd, $\gamma \bmod 2$ is the logical AND of the two operand parities.
AND is linearly separable while XOR is not \citep{minsky1969perceptrons}.
Both parities are already linearly readable before the MLP ($0.99$ or above for both $\alpha \bmod 2$ and $b \bmod 2$ on $p = 83$).
Therefore, a linear probe recovers any separable function of them with no multiplication:
Table~\ref{tab:mod2bool} gives the full set.

The model nonetheless computes its mod-$2$ residue in the MLP.
Ablating the mod-$2$ band of the MLP output drops $A_2$ to between $0.749$ and $0.762$ across the nine models, against a baseline chance of $0.750$.
The early reading is therefore linearly accessible but unused, which is exactly the probe false positive that the causal tests in the following sections are there to catch.
We do not characterize how attention places the two parity bits in the stream, which would require analyzing the query-key circuit.
We do not extend the account to the larger streams, which also sit above their baseline chance before the MLP.

\begin{table}[H]
\caption{Linear probe accuracy for every Boolean function of the two operand parities
$\alpha \bmod 2$ and $b \bmod 2$, read before and after the MLP at the answer position, for the
display model of each prime. ``sep.'' marks whether the target is linearly separable in those two
bits. Every separable target is readable before the MLP; the two that are not separable sit at
their baseline until the MLP supplies the interaction.}
\label{tab:mod2bool}
\begin{center}
\small
\begin{tabular}{llcccccc}
\hline
 & & \multicolumn{2}{c}{$p = 83$} & \multicolumn{2}{c}{$p = 127$} & \multicolumn{2}{c}{$p = 131$} \\ \cline{3-4} \cline{5-6} \cline{7-8}
target & sep. & pre & post & pre & post & pre & post \\
\hline
$\alpha \bmod 2$ & yes & 0.994 & 0.825 & 1.000 & 1.000 & 1.000 & 0.754 \\
$b \bmod 2$ & yes & 1.000 & 0.753 & 1.000 & 1.000 & 1.000 & 0.749 \\
$\alpha \wedge b \;(= \gamma \bmod 2)$ & yes & 1.000 & 0.999 & 1.000 & 1.000 & 1.000 & 1.000 \\
$\alpha \vee b$ & yes & 0.992 & 0.995 & 1.000 & 0.998 & 1.000 & 1.000 \\
$(\lnot \alpha) \wedge b$ & yes & 0.987 & 0.742 & 1.000 & 1.000 & 1.000 & 0.801 \\
$\alpha \oplus b$ & no & 0.496 & 0.970 & 0.503 & 0.997 & 0.484 & 1.000 \\
$\lnot(\alpha \oplus b)$ & no & 0.492 & 0.969 & 0.499 & 0.997 & 0.493 & 1.000 \\
\hline
\end{tabular}
\end{center}
\end{table}

Baseline chance is $0.500$ for the four two-class targets that are balanced and $0.750$ for the
three whose majority residue is $3/4$.
The separable and non-separable rows separate cleanly in all three models: every separable target
reads between $0.987$ and $1.000$ before the MLP, while $\alpha \oplus b$ and its negation read
between $0.484$ and $0.513$ against a baseline of $0.500$, and only reach $0.969$ to $1.000$ after
the MLP.
The ranges quoted here are over repeated runs, because a probe whose target is not present reads
its baseline plus noise: the probes sitting at a baseline move by up to $0.06$ between runs on
non-deterministic hardware, while every reading a claim rests on is at $0.98$ or above.

\section{The Clock inside each prime stream}
\label{app:clock}

On the units of a prime stream $m$, the stream logarithm turns the product into a sum: $L(r_\alpha r_b) = L(r_\alpha) + L(r_b) \bmod (m-1)$.
In that coordinate, \citet{zhong2023clock} tell two algorithms apart by the logit of the correct answer.
In a Clock it depends on $L(r_\alpha) + L(r_b)$ alone; in a Pizza it also depends on $L(r_\alpha) - L(r_b)$.
A single neuron cannot decide this.
After the ReLU, the identity $\cos x \cos y = \tfrac{1}{2}[\cos(x + y) + \cos(x - y)]$ gives every neuron equal sum and difference terms.
The difference terms can cancel only when the neurons are read out together.

We therefore test each stream's read-out.
For stream $m$, we take its share of the correct answer's logit, $C_m(\gamma)$ in Equation~\ref{eq:streamlogit}, and average it over the inputs in each unit residue cell $(r_\alpha, r_b)$.
On this $(m-1) \times (m-1)$ grid in stream-logarithm order, we split the 2-D spectrum into the sum diagonal (Clock), the difference diagonal (Pizza), the Nyquist bin, terms in one operand only, and the rest.
At the Nyquist bin, $\cos(\pi(L_\alpha + L_b)) = \cos(\pi(L_\alpha - L_b))$, so sum and difference coincide.
This term is the quadratic character of the product, a function of the sum.

Table~\ref{tab:clockstream} gives every prime stream.
No stream has a difference term: the difference diagonal holds at most $0.08$ of the energy.
At $p = 83$ the read-out lies on the sum diagonal ($0.91$ to $0.97$).
In the smaller streams, much of it sits on the Nyquist bin or on terms in one operand only.
A one-operand term makes the push on the correct answer stronger for some operands than for others; it is neither a Clock nor a Pizza term.
The causal side of the test is in Appendix~\ref{app:rotation}: turning the two operands in opposite directions leaves the answer unchanged.

The model's full correct logit also contains the other streams and the attention and skip paths.
For mod $7$ of $p = 127$ seed 43, it carries a difference term of $0.58$ that the stream's own read-out does not have ($0.05$).
We omit the gradient-symmetricity test of \citet{zhong2023clock}.
It is informative only when the target is symmetric in the two operands, and ours is not, since $a$ enters through $\log_g$ and $b$ directly.

\begin{table}[H]
\caption{Each prime stream's push on the correct logit, on the unit residue cells in stream-logarithm order: shares of its 2-D spectral energy on the sum diagonal, the difference diagonal, the Nyquist bin, terms in one operand only, and the rest.}
\label{tab:clockstream}
\begin{center}
\small
\begin{tabular}{lcccccc}
\hline
model & $m$ & sum & difference & Nyquist & one operand & other \\
\hline
$p = 83$ seed 44 & $41$ & $0.97$ & $0.00$ & $0.00$ & $0.02$ & $0.01$ \\
$p = 83$ seed 45 & $41$ & $0.91$ & $0.00$ & $0.00$ & $0.05$ & $0.04$ \\
$p = 83$ seed 46 & $41$ & $0.97$ & $0.00$ & $0.00$ & $0.01$ & $0.01$ \\
$p = 127$ seed 43 & $7$ & $0.19$ & $0.05$ & $0.61$ & $0.14$ & $0.01$ \\
$p = 127$ seed 45 & $7$ & $0.03$ & $0.05$ & $0.06$ & $0.85$ & $0.00$ \\
$p = 127$ seed 46 & $7$ & $0.25$ & $0.01$ & $0.71$ & $0.02$ & $0.00$ \\
$p = 131$ seed 17 & $13$ & $0.51$ & $0.01$ & $0.47$ & $0.00$ & $0.01$ \\
$p = 131$ seed 17 & $5$ & $0.84$ & $0.03$ & $0.02$ & $0.08$ & $0.03$ \\
$p = 131$ seed 67 & $13$ & $0.25$ & $0.08$ & $0.66$ & $0.01$ & $0.00$ \\
$p = 131$ seed 67 & $5$ & $0.00$ & $0.02$ & $0.67$ & $0.30$ & $0.01$ \\
$p = 131$ seed 69 & $13$ & $0.71$ & $0.02$ & $0.02$ & $0.14$ & $0.12$ \\
$p = 131$ seed 69 & $5$ & $0.16$ & $0.01$ & $0.60$ & $0.18$ & $0.05$ \\
\hline
\end{tabular}
\end{center}
\end{table}

\section{The read-out test, and one statistic that is tautological}
\label{app:readout}

\begin{figure}[H]
\begin{center}
\includegraphics[width=\textwidth]{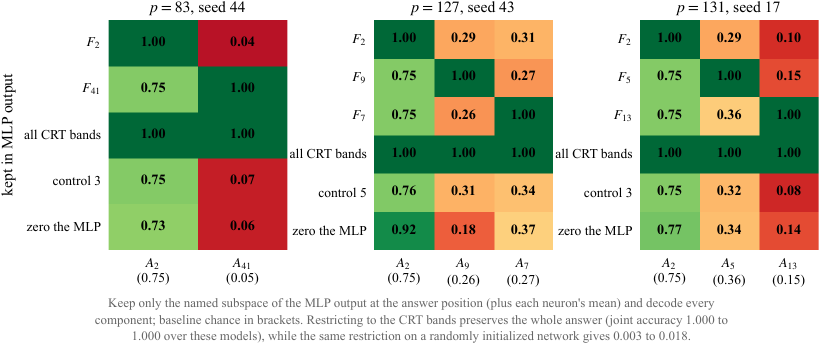}
\end{center}
\caption{Restriction: keep only the named subspace of the MLP output and decode every component.
The row that carries the claim is ``all CRT bands''.}
\label{fig:readout}
\end{figure}

Figure~\ref{fig:readout} gives the restriction matrices. Rows are what was kept in the MLP
output at the answer position, columns the decoded component.

\textbf{What is not reported, and why.} The natural statistic here is ``are the band's logits a
function of $\gamma \bmod m$ alone''. That statistic is \emph{tautological}. The band basis is
built from $\{\cos, \sin\}(2\pi k \gamma / q)$ for $k \in F_m$ evaluated over the dataset, so
projecting the activations onto it forces every neuron's column into the span of those
characters, and any function on $\mathbb{Z}/q\mathbb{Z}$ supported on $F_m$ is a function of
$\gamma \bmod m$. We confirmed the consequence: on a randomly initialized network the
corresponding matrix is the identity to three decimals, diagonal $1.000$ and off-diagonal
$0.000$. It measures the projection, not the network, and we report the decode instead, which
must pass through $W_U$ and an argmax over answer tokens.

\textbf{What the decode shows.} Restricting to the union of the CRT bands leaves joint accuracy
at $0.966$ to $1.000$ across the nine models, against $0.003$ to $0.018$ for the randomly
initialized control. Restricting to a single band $F_m$ leaves $A_m$ at $0.976$ or above while
every other component drops to its baseline chance. Restricting to the non-CRT control band
leaves every component at its baseline.

One consistency check comes free. When only band $F_m$ is kept, the joint accuracy should equal
the product of the per-component decodes if the read-out treats the components as independent
factors, since the surviving component is then correct always and the others only at their
majority rate. The largest deviation from that product over the nine models is $0.036$.

\section{Recombination at the logits}
\label{app:logits}

The model has no LayerNorm, so each logit is a sum of one term per MLP neuron plus the attention and skip paths.
We group the neurons by stream $S_m$, with the input-side assignment of Section~\ref{sec:neurons}.
The logit of a candidate answer $g^{\gamma'}$ then splits into one share per stream:
\begin{equation}
\ell(\gamma') \;=\; \sum_{m} C_m(\gamma') + \text{rest}, \qquad C_m(\gamma') \;=\; \sum_{n \in S_m} \mathrm{ReLU}(X_n)\, \mathbf{w}^{\mathrm{out}}_n \cdot \mathbf{u}_{g^{\gamma'}} ,
\label{eq:streamlogit}
\end{equation}
where $\mathbf{w}^{\mathrm{out}}_n$ is row $n$ of $W_{\mathrm{out}}$, $\mathbf{u}_c$ is column $c$ of $W_U$, and the rest is the attention and skip paths.
We group by neurons, not by bands.
A band's share of the logits is a function of $\gamma \bmod m$ by construction (Appendix~\ref{app:readout}).
The stream assignment uses only how each neuron reads $\alpha$ and $b$, never $\gamma$ or $W_U$.

\begin{figure}[H]
\begin{center}
\includegraphics[width=\textwidth]{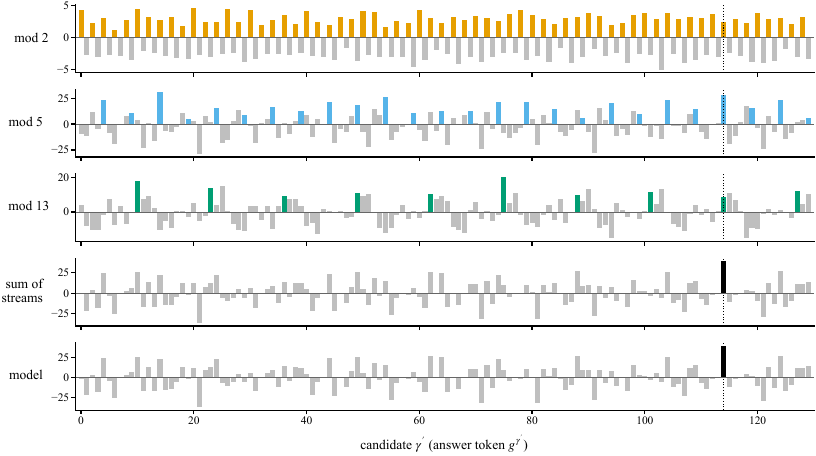}
\end{center}
\caption{The input $a = 3$, $b = 7$ of $p = 131$ seed 17, whose answer has $\gamma = 114$, that is $(0, 4, 10)$ modulo $(2, 5, 13)$. Each row is one stream's share $C_m(\gamma')$ of every candidate's logit, centred over the candidates. Coloured bars are the candidates with the answer's residue for that stream. The answer is the only candidate coloured in all three rows, and the sum of the shares peaks there, as does the model's logit.}
\label{fig:logitexample}
\end{figure}

\textbf{Each share tracks its residue.}
Figure~\ref{fig:logitexample} shows the shares for one input.
For each input and stream, we take the residue class of candidates with the largest mean share and compare it with $\gamma \bmod m$.
For every stream except mod $2$, the two agree on $0.66$ to $1.00$ of inputs, against a majority rate of $0.05$ to $0.36$ (Table~\ref{tab:logits}).
The mod-$2$ share separates the answer's parity perfectly in all nine models.
Its push toward odd candidates is larger on every input with an odd answer than on any input with an even answer.
In eight models this push is also positive on most inputs with an even answer, so the share's own peak is often odd.
The other streams push toward even candidates on $0.92$ to $1.00$ of inputs, which sets the threshold.
This is the AND gate of Appendix~\ref{app:mod2}, with its offset supplied by the other streams.
The shares alone, without the attention and skip paths, select the correct answer on $0.997$ to $1.000$ of inputs.

\begin{table}[H]
\caption{Per-stream logit shares. ``Streams alone'': the argmax of $\sum_m C_m$ is the answer. ``Peak'': the residue class with the largest mean share is $\gamma \bmod m$. Majority rates: $0.75$ for mod $2$, $0.05$ for mod $41$, $0.26$ for mod $9$, $0.27$ for mod $7$, $0.36$ for mod $5$ and $0.15$ for mod $13$.}
\label{tab:logits}
\begin{center}
\small
\begin{tabular}{lccl}
\hline
model & streams alone & peak, mod $2$ & peak, other streams \\
\hline
$p = 83$ seed 44 & $1.000$ & $0.48$ & 41: $0.98$ \\
$p = 83$ seed 45 & $1.000$ & $0.40$ & 41: $1.00$ \\
$p = 83$ seed 46 & $1.000$ & $0.47$ & 41: $1.00$ \\
$p = 127$ seed 43 & $1.000$ & $0.29$ & 9: $0.85$, 7: $0.82$ \\
$p = 127$ seed 45 & $1.000$ & $0.30$ & 9: $0.66$, 7: $0.76$ \\
$p = 127$ seed 46 & $0.997$ & $0.40$ & 9: $0.81$, 7: $0.91$ \\
$p = 131$ seed 17 & $1.000$ & $1.00$ & 5: $1.00$, 13: $0.82$ \\
$p = 131$ seed 67 & $1.000$ & $0.37$ & 5: $0.93$, 13: $1.00$ \\
$p = 131$ seed 69 & $1.000$ & $0.37$ & 5: $1.00$, 13: $1.00$ \\
\hline
\end{tabular}
\end{center}
\end{table}

\textbf{Stream swaps.}
For each target input, we draw a source input whose answer differs from the target's in every CRT component.
We copy the activations of stream $m$'s neurons from the source and keep everything else from the target.
If the unembedding reads each stream's residue on its own, the model outputs the CRT composite: the source's residue mod $m$ with the target's other residues.
That token is neither input's answer.
In the band patching of Section~\ref{sec:ev-causal}, the source differs at one residue, so the composite is the source's own answer; here it is a third token.
In the control, the source agrees with the target mod $m$, and the answer should not change.
Copying every stream from its own source should assemble the answer from the residues of two or three inputs.
Table~\ref{tab:swaps} gives every model.
The composite appears on $0.65$ to $1.00$ of inputs, and on $0.99$ or more at $p = 83$.
The control leaves $0.85$ or more of the answers unchanged.
The weakest model is $p = 131$ seed 67, whose mod-$5$ and mod-$13$ streams are entangled (Appendix~\ref{app:anomalies}).

\begin{table}[H]
\caption{Stream swaps at the MLP neurons: share of inputs whose answer is the predicted CRT composite when one stream is copied from the source, the lowest share left unchanged by the same-residue control, and the share that is the composite when every stream comes from its own source.}
\label{tab:swaps}
\begin{center}
\small
\begin{tabular}{llcc}
\hline
model & one stream swapped & control & all streams \\
\hline
$p = 83$ seed 44 & 2: $0.99$, 41: $0.99$ & $1.00$ & $1.00$ \\
$p = 83$ seed 45 & 2: $1.00$, 41: $0.99$ & $0.99$ & $0.99$ \\
$p = 83$ seed 46 & 2: $1.00$, 41: $1.00$ & $1.00$ & $1.00$ \\
$p = 127$ seed 43 & 2: $0.95$, 9: $0.99$, 7: $0.94$ & $0.99$ & $0.97$ \\
$p = 127$ seed 45 & 2: $0.97$, 9: $0.98$, 7: $0.93$ & $0.99$ & $0.97$ \\
$p = 127$ seed 46 & 2: $0.93$, 9: $0.86$, 7: $0.87$ & $0.92$ & $0.91$ \\
$p = 131$ seed 17 & 2: $0.98$, 5: $0.89$, 13: $0.88$ & $0.91$ & $0.92$ \\
$p = 131$ seed 67 & 2: $1.00$, 5: $0.65$, 13: $0.72$ & $0.85$ & $0.68$ \\
$p = 131$ seed 69 & 2: $1.00$, 5: $0.89$, 13: $0.88$ & $0.96$ & $0.87$ \\
\hline
\end{tabular}
\end{center}
\end{table}

\section{The permutation null}
\label{app:permnull}

The control for a prominence ratio is a random token order. A single random order, which is what
the earlier version of this analysis used, cannot say whether an observed ratio is unusual, so we
draw $200$ orders per map and report the resulting null distribution. The $p$-value is the
add-one estimator $p = (1 + \#\{\text{null} \geq \text{observed}\})/(n+1)$, which is bounded
below by $1/201 \approx 0.005$ rather than reaching zero; a reported $p \leq 0.005$ therefore
means no null draw matched the observation. The discrete-log
order is the observed statistic and is not part of the null sample.
The discrete-log order gives $1.59$ to $2.57$ for $W_E$ and $1.95$ to $5.40$ for $W_U$, which is $14$ to $85$ null standard deviations above the null mean and above every draw in all nine models, an empirical $p \leq 0.005$ at this sample size.
For the CRT-aligned heads: $18$ of $36$ heads in total, each at $p \leq 0.005$, while every one of the other $18$ sits at $p \geq 0.025$.

\begin{figure}[H]
\begin{center}
\includegraphics[width=\textwidth]{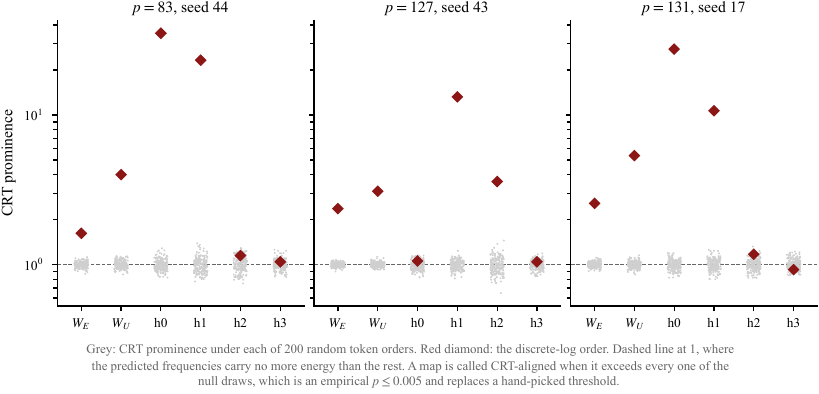}
\end{center}
\caption{CRT prominence under $200$ random token orders (grey) against the discrete-log order
(red). Note the log scale: the null sits on $1$ with standard deviation $0.03$ to $0.11$, and the
aligned maps are one to two orders of magnitude above it.}
\label{fig:permnull}
\end{figure}

\section{More controls}
\label{app:checks}

\textbf{A size-matched null.}
At $p = 83$, the CRT set holds $21$ of the $41$ frequencies, so a prominence near $2$ needs its own reference.
We draw $2{,}000$ random frequency sets of the same size as the CRT set and compute the same ratio.
Every model's prominence exceeds every draw, at the MLP output and at the read-out (Table~\ref{tab:nullsize}).

\begin{table}[H]
\caption{CRT prominence of the $\gamma$-spectrum against $2{,}000$ random frequency sets of the same size.}
\label{tab:nullsize}
\begin{center}
\small
\begin{tabular}{lccccc}
\hline
 & \multicolumn{3}{c}{MLP output} & \multicolumn{2}{c}{read-out} \\
model & observed & null mean & null max & observed & null max \\
\hline
$p = 83$ seed 44 & $1.91$ & $1.01$ & $1.52$ & $2.01$ & $1.55$ \\
$p = 83$ seed 45 & $1.99$ & $1.01$ & $1.46$ & $2.00$ & $1.51$ \\
$p = 83$ seed 46 & $2.03$ & $1.01$ & $1.51$ & $2.02$ & $1.49$ \\
$p = 127$ seed 43 & $5.06$ & $1.01$ & $4.62$ & $5.75$ & $4.21$ \\
$p = 127$ seed 45 & $4.64$ & $1.03$ & $2.53$ & $5.29$ & $3.80$ \\
$p = 127$ seed 46 & $4.39$ & $1.04$ & $3.61$ & $4.43$ & $3.04$ \\
$p = 131$ seed 17 & $4.62$ & $1.03$ & $3.22$ & $4.76$ & $3.08$ \\
$p = 131$ seed 67 & $4.71$ & $1.00$ & $2.43$ & $4.82$ & $2.64$ \\
$p = 131$ seed 69 & $4.45$ & $1.02$ & $3.08$ & $4.86$ & $2.95$ \\
\hline
\end{tabular}
\end{center}
\end{table}

\textbf{Both token orders.}
Table~\ref{tab:orders} gives the prominence of $W_E$ and $W_U$ with rows in discrete-log, natural and random order.
$W_E$ carries the CRT bands in both orders, while $W_U$ carries them in discrete-log order only.
The last two columns are the neurons' median CRT share: the $\alpha$ part in discrete-log order and the $b$ part in natural order.

\begin{table}[H]
\caption{CRT prominence of $W_E$ and $W_U$ in three token orders, and the neurons' median CRT share by operand.}
\label{tab:orders}
\begin{center}
\small
\begin{tabular}{lcccccccc}
\hline
 & \multicolumn{3}{c}{$W_E$} & \multicolumn{3}{c}{$W_U$} & \multicolumn{2}{c}{neurons} \\
model & log & natural & random & log & natural & random & $\alpha$ (log) & $b$ (natural) \\
\hline
$p = 83$ seed 44 & $1.62$ & $1.55$ & $0.98$ & $4.00$ & $0.98$ & $1.02$ & $1.00$ & $1.00$ \\
$p = 83$ seed 45 & $1.59$ & $1.42$ & $0.97$ & $1.95$ & $0.96$ & $1.00$ & $0.99$ & $0.99$ \\
$p = 83$ seed 46 & $1.71$ & $1.65$ & $0.94$ & $2.99$ & $0.99$ & $0.93$ & $1.00$ & $1.00$ \\
$p = 127$ seed 43 & $2.37$ & $2.25$ & $1.02$ & $3.10$ & $0.98$ & $1.01$ & $0.95$ & $0.96$ \\
$p = 127$ seed 45 & $2.52$ & $2.61$ & $1.05$ & $5.40$ & $0.91$ & $0.99$ & $0.97$ & $0.95$ \\
$p = 127$ seed 46 & $2.53$ & $2.54$ & $0.99$ & $4.00$ & $0.99$ & $1.02$ & $0.98$ & $0.97$ \\
$p = 131$ seed 17 & $2.57$ & $2.70$ & $0.99$ & $5.36$ & $1.00$ & $0.92$ & $0.99$ & $0.99$ \\
$p = 131$ seed 67 & $2.27$ & $2.30$ & $1.05$ & $3.89$ & $1.01$ & $1.00$ & $0.98$ & $0.97$ \\
$p = 131$ seed 69 & $2.12$ & $2.30$ & $1.02$ & $3.41$ & $1.01$ & $1.02$ & $0.99$ & $0.99$ \\
\hline
\end{tabular}
\end{center}
\end{table}

\textbf{A competing implementation.}
If a stream computed the sum $(\alpha + b) \bmod m$ instead of the product, a probe after the MLP would read the sum.
At $p = 83$, the mod-$41$ probe reads the product at $1.000$ and the sum at $0.023$ to $0.029$, its chance level.
For small $m$, the code after the MLP makes almost any function of the two residues readable.
We therefore compare the sum with random partitions of the $m \times m$ residue grid into $m$ equal classes (Table~\ref{tab:sumprobe}).
The product reads at $0.999$ to $1.000$ in every case.
The sum reads worse than an arbitrary partition in four of the five cases, and only slightly better in the fifth (mod $9$).

\begin{table}[H]
\caption{Probes after the MLP on the model's $60/40$ split: the product $\gamma \bmod m$, the sum $(\alpha + b) \bmod m$, and random equal-size partitions of the residue grid (mean of $5$ draws).}
\label{tab:sumprobe}
\begin{center}
\small
\begin{tabular}{lcccc}
\hline
model & $m$ & product & sum & random partition \\
\hline
$p = 131$ seed 17 & $5$ & $0.999$ & $0.533$ & $0.937$ \\
$p = 131$ seed 69 & $5$ & $1.000$ & $0.833$ & $0.998$ \\
$p = 131$ seed 17 & $13$ & $1.000$ & $0.261$ & $0.360$ \\
$p = 127$ seed 43 & $7$ & $1.000$ & $0.401$ & $0.671$ \\
$p = 127$ seed 43 & $9$ & $1.000$ & $0.497$ & $0.441$ \\
\hline
\end{tabular}
\end{center}
\end{table}

\section{Beyond the analysis set}
\label{app:beyond}

\textbf{Four streams: $p = 211$.}
Here $q = 210 = 2 \times 3 \times 5 \times 7$ gives four streams, and four of the six seeds grok (Table~\ref{tab:models}).
We ran the same tests on all four (Table~\ref{tab:p211}).
The weights carry the CRT bands: the prominence is $3.2$ to $3.5$ for $W_E$ and $4.8$ to $7.5$ for $W_U$, against about $1$ for a random token order, and $5.4$ to $6.0$ for the MLP output.
After the MLP, every stream's residue is linearly readable ($0.999$ to $1.000$), while the control modulus $11$ stays at $0.11$ to $0.18$.
Ablating a band takes its own decode to or below its baseline in $15$ of the $16$ cases, and the other decodes stay at $0.83$ or above.
The exception is mod $5$ of seed 42, which stays at $0.49$ against $0.36$.
As for mod $9$ at $p = 127$, mod $7$ lands below its baseline in all four seeds.

\begin{table}[H]
\caption{$p = 211$: CRT prominence of $W_E$, $W_U$ and the MLP output, the decode of each stream after its own band is ablated, and the smallest decode of any other stream under any band ablation.}
\label{tab:p211}
\begin{center}
\small
\begin{tabular}{lcccccccc}
\hline
model & $W_E$ & $W_U$ & MLP & $A_2$ & $A_3$ & $A_5$ & $A_7$ & smallest other \\
\hline
$p = 211$ seed 42 & $3.51$ & $4.84$ & $6.00$ & $0.751$ & $0.550$ & $0.491$ & $0.237$ & $0.830$ \\
$p = 211$ seed 44 & $3.29$ & $6.65$ & $5.63$ & $0.750$ & $0.541$ & $0.253$ & $0.141$ & $0.846$ \\
$p = 211$ seed 46 & $3.17$ & $7.45$ & $5.71$ & $0.750$ & $0.560$ & $0.350$ & $0.144$ & $0.948$ \\
$p = 211$ seed 47 & $3.27$ & $6.41$ & $5.38$ & $0.755$ & $0.555$ & $0.351$ & $0.195$ & $0.900$ \\
\hline
baseline & & & & $0.750$ & $0.556$ & $0.360$ & $0.265$ & \\
\hline
\end{tabular}
\end{center}
\end{table}

\textbf{Half width.}
We trained nine 1-layer models at half width ($d_{\mathrm{model}} = d_{\mathrm{mlp}} = 256$) with the same recipe, at $p = 47$, $53$ and $59$.
Five grokked: two of three at $p = 47$ and three of three at $p = 59$.
None grokked at $p = 53$; they plateau between $96.2\%$ and $99.4\%$, and we have no full-width model at $p = 53$ to compare with.
In the five grokked models the same tests hold (Table~\ref{tab:halfwidth}).
The prominence is $1.5$ to $1.7$ for $W_E$, $2.8$ to $3.9$ for $W_U$ and $1.9$ to $2.3$ for the MLP output.
Ablating a band takes its own decode to its baseline or below, and the other decodes stay at $0.994$ or above.
Patching transplants the residue on $0.95$ to $1.00$ of inputs, and after the MLP both streams read at $0.999$ to $1.000$.

\begin{table}[H]
\caption{Half-width models: grok epoch, CRT prominence, the decode of each stream after its own band is ablated ($A_m$ for the large stream $m = 23$ or $29$), the smallest other decode, and the smallest share of inputs whose residue follows the source under patching.}
\label{tab:halfwidth}
\begin{center}
\small
\begin{tabular}{lcccccccc}
\hline
model & grok & $W_E$ & $W_U$ & MLP & $A_2$ & $A_m$ & smallest other & patching \\
\hline
$p = 47$ seed 42 & 8{,}900 & $1.59$ & $3.36$ & $1.96$ & $0.750$ & $0.085$ & $1.000$ & $0.997$ \\
$p = 47$ seed 43 & 6{,}500 & $1.52$ & $3.31$ & $2.25$ & $0.768$ & $0.081$ & $0.994$ & $0.990$ \\
$p = 59$ seed 42 & 9{,}900 & $1.48$ & $3.67$ & $2.29$ & $0.750$ & $0.031$ & $1.000$ & $0.950$ \\
$p = 59$ seed 43 & 9{,}300 & $1.58$ & $2.76$ & $2.01$ & $0.750$ & $0.068$ & $1.000$ & $1.000$ \\
$p = 59$ seed 44 & 9{,}900 & $1.68$ & $3.91$ & $1.92$ & $0.749$ & $0.062$ & $0.995$ & $0.986$ \\
\hline
\end{tabular}
\end{center}
\end{table}
Baselines: $0.750$ for mod $2$, $0.085$ for mod $23$ and $0.068$ for mod $29$.

\section{Where the causal tests depart from the prediction}
\label{app:anomalies}

\begin{figure}[H]
\begin{center}
\includegraphics[width=\textwidth]{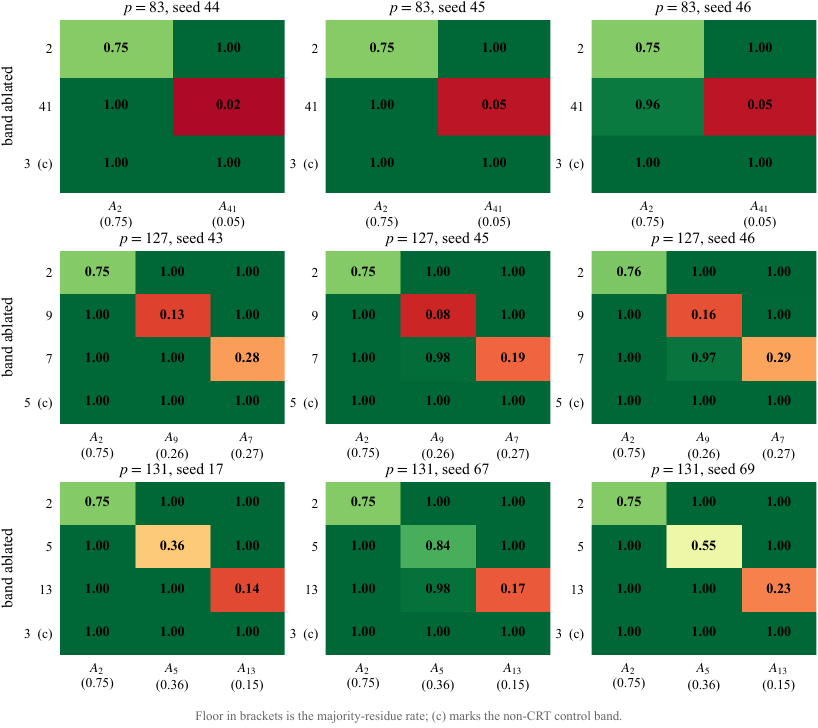}
\end{center}
\caption{Necessity, all nine models.}
\label{fig:ablationall}
\end{figure}

\begin{figure}[H]
\begin{center}
\includegraphics[width=\textwidth]{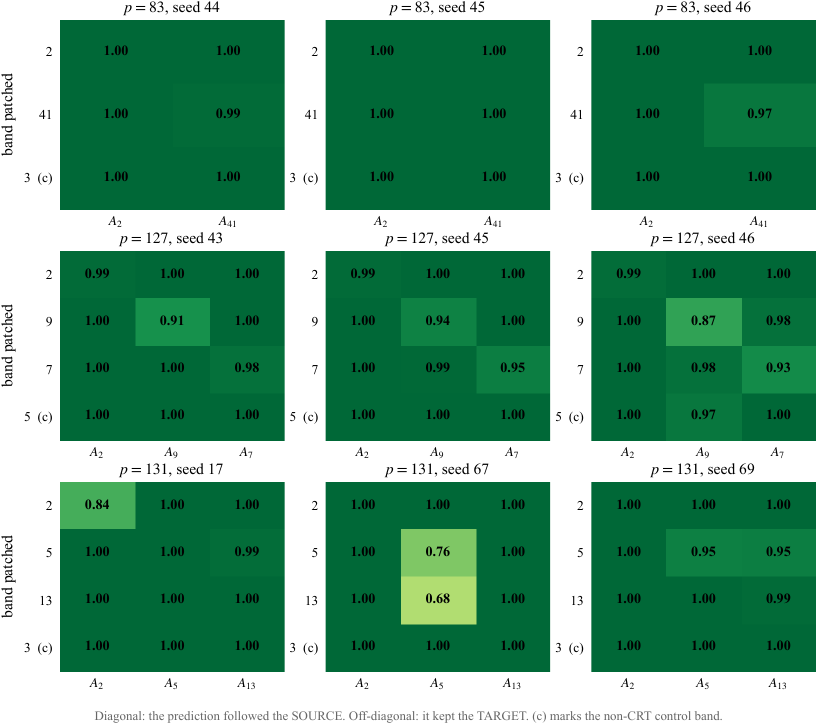}
\end{center}
\caption{Sufficiency, all nine models.}
\label{fig:patchingall}
\end{figure}

Five departures show up across the nine models. All are visible in
Figures~\ref{fig:ablationall} and~\ref{fig:patchingall}. We group them by kind, because two
distinct things are happening: a band whose removal takes its component \emph{below} chance, and
a band that is not the sole carrier of its component.

\textbf{Three components fall below their baseline chance.}
Ablating the mod-$9$ band of $p = 127$ leaves $A_9$ at $0.132$, $0.080$ and $0.156$ on seeds 43,
45 and 46, against a baseline chance of $0.259$; ablating the mod-$7$ band of the same prime
leaves $A_7$ at $0.190$ on seed 45, against $0.265$; and ablating the mod-$41$ band of $p = 83$
leaves $A_{41}$ at $0.022$ on seed 44, against $0.048$. A component that has merely lost its
information should land on its baseline, not beneath it, so in these cases the intervention is not
only deleting the residue but pushing the prediction toward a wrong one.

Removing a subspace is not the same as removing information, because the projection also
perturbs what remains. The majority-residue rate is therefore the
baseline chance a model reaches when it has \emph{only} lost the residue, and is better read as a reference
point than as a hard lower bound. We do not have an account of why these components in
particular overshoot it.

\textbf{Three components resist ablation, staying above their baseline.}
For mod-$5$ of $p = 131$, $A_5$ drops to $0.357$ on seed 17, which is its baseline chance of
$0.360$, but only to $0.546$ on seed 69 and $0.840$ on seed 67. For mod-$13$ of the same prime,
$A_{13}$ drops to $0.144$ on seed 17, at its baseline of $0.148$, but only to $0.170$ on seed 67
and $0.231$ on seed 69. For mod-$7$ of $p = 127$, $A_7$ ends at $0.277$ and $0.286$ on seeds 43
and 46 against a baseline of $0.265$, which is at baseline rather than above it. In the cases that
stay clearly above, the band is not the sole carrier of that residue in that model. This is the
sense in which the independence of the streams is approximate rather than exact, and the abstract's
claim that each band controls its own stream should be read as holding cleanly on the large
majority of component-seed pairs rather than on all of them.

\textbf{The same model leaks under patching.}
On $p = 131$ seed 67, patching the mod-$13$ band drops the mod-$5$ decode to $0.678$, the lowest
off-diagonal entry anywhere in the nine models; the next lowest is $0.953$. Combined with the
weak ablation above and with the weakest sufficiency diagonal in the set ($0.762$ for mod-$5$),
this is one phenomenon rather than three: on that seed the mod-$5$ and mod-$13$ streams are
partly entangled rather than independent, so an intervention on either moves the other. The
mechanism is clean on the other eight models and we report this one as a genuine exception.

\section{Causal interventions across every seed}
\label{app:causalall}

The main-body matrices show one model per prime. These are all nine, one row per prime and one
column per seed, and they are where the seed-to-seed spread lives. Two cases the main text calls
out are visible here: the mod-$9$ component of $p = 127$ lands below its baseline chance in all
three seeds, and the mod-$5$ component of $p = 131$ falls to $0.357$ on seed 17 but only to
$0.546$ and $0.840$ on seeds 69 and 67.

\section{The prime-power filtration in detail}
\label{app:gelu113}

\textbf{Why the characters inherit the filtration.}
The quotient maps of Equation~\ref{eq:filtration} are reduction modulo successive powers of
$\ell$, so each term is a coarsening of the one to its left. Dually, a character of
$\mathbb{Z}/\ell^{t}\mathbb{Z}$ pulls back along the reduction
$\mathbb{Z}/\ell^{e}\mathbb{Z} \twoheadrightarrow \mathbb{Z}/\ell^{t}\mathbb{Z}$ to a character of
$\mathbb{Z}/\ell^{e}\mathbb{Z}$ whose order still divides $\ell^{t}$. The characters of order
dividing $\ell^{t}$ therefore form a subgroup, and these subgroups nest,
\begin{equation}
1 \;\subset\; \widehat{\mathbb{Z}/\ell\mathbb{Z}} \;\subset\; \widehat{\mathbb{Z}/\ell^{2}\mathbb{Z}}
\;\subset\; \cdots \;\subset\; \widehat{\mathbb{Z}/\ell^{e}\mathbb{Z}} ,
\label{eq:dualfiltration}
\end{equation}
an increasing chain dual to the decreasing chain of quotients. The relation between orders is
containment, not interaction. Concretely, writing the residue in base $\ell$ as
$\gamma \bmod \ell^{e} = d_0 + \ell d_1 + \cdots + \ell^{e-1} d_{e-1}$, a character of order
$\ell^{t}$ sees only the bottom $t$ digits.

\textbf{What the ablation predicts, digit by digit.}
Ablating the characters of order exactly $\ell^{t}$ should break digit $d_{t-1}$ and leave every
lower digit intact. The decodes then inherit the damage by conjunction, since $A_{\ell^{s}}$
requires $d_0, \ldots, d_{s-1}$ to be simultaneously correct. Decoding the digits separately
confirms this directly.

\begin{table}[H]
\caption{Per-digit decode under each order ablation, $p = 113$ GELU, mod-$16$ component. The
bold diagonal is the digit each order carries. Every digit below the ablated order survives at
$0.9$ or above; the $A_{2^{s}}$ columns are the conjunctions of the digits to their left.}
\label{tab:digits16}
\begin{center}
\small
\begin{tabular}{lccccccccc}
\hline
ablated order & rank & $d_0$ & $d_1$ & $d_2$ & $d_3$ & $A_2$ & $A_4$ & $A_8$ & $A_{16}$ \\
\hline
none                        & --- & 1.000 & 1.000 & 1.000 & 1.000 & 1.000 & 1.000 & 1.000 & 1.000 \\
order-$2$ $\{56\}$          & 1 & \textbf{0.920} & 0.956 & 0.953 & 0.964 & 0.920 & 0.920 & 0.920 & 0.920 \\
order-$4$ $\{28\}$          & 2 & 1.000 & \textbf{0.876} & 0.876 & 1.000 & 1.000 & 0.876 & 0.876 & 0.876 \\
order-$8$ $\{14,42\}$       & 4 & 0.999 & 0.983 & \textbf{0.631} & 0.650 & 0.999 & 0.983 & 0.622 & 0.528 \\
order-$16$ $\{7,21,35,49\}$ & 8 & 1.000 & 0.999 & 1.000 & \textbf{0.429} & 1.000 & 0.999 & 0.999 & 0.428 \\
full band                   & 15 & 0.696 & 0.541 & 0.568 & 0.554 & 0.696 & 0.393 & 0.256 & 0.184 \\
control $3$ (non-CRT)       & --- & 1.000 & 1.000 & 1.000 & 1.000 & 1.000 & 1.000 & 1.000 & 1.000 \\
\hline
baseline chance             &     &       &       &       &       & 0.750 & 0.500 & 0.312 & 0.188 \\
\hline
\end{tabular}
\end{center}
\end{table}

\textbf{Breadth and depth are independent.}
A low-order ablation touches more of the answer, because every residue depends on $d_0$, but it
touches it less, because a projection can remove only as much as the subspace it removes spans.
The order-$2$ level is a single frequency at the Nyquist bin $q/2$, where
$\sin(2\pi k \gamma / q)$ vanishes identically, so it contributes one direction rather than two.
Severity tracks rank exactly: $0.920$, $0.876$, $0.631$, $0.429$ for ranks $1$, $2$, $4$, $8$.

\textbf{The same filtration with $\ell = 3$.}
The mod-$9$ component of $p = 127$ has two orders rather than four: the frequency $42$ has order
$3$ and $\{14, 28, 56\}$ have order $9$. Removing the order-$3$ character takes $A_3$ and $A_9$
down together, to $0.773$ and $0.773$ on seed 43, and to the same pair of equal values on the
other two seeds. Removing the order-$9$ characters leaves $A_3$ at $1.000$ and takes $A_9$ to
$0.157$. The asymmetry is the filtration. That $\gamma \bmod 3$ is a quantity the model
represents, and not an artifact of our decoder, is confirmed by a probe: for $p = 127$ the mod-$3$
probe reaches $100.0\%$ at the read-out against a random-label control of $51.6\%$, while for
$p = 83$ and $p = 131$, where $3 \nmid q$, the same probe sits between $31\%$ and $40\%$ against a
baseline of $33\%$.

\begin{figure}[H]
\begin{center}
\includegraphics[width=0.64\textwidth]{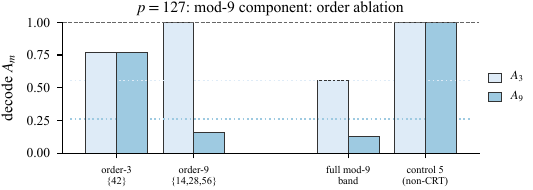}
\end{center}
\caption{The mod-$9$ component of $p = 127$, two orders. The ReLU model of $p = 113$ is next to the GELU model in Figure~\ref{fig:filt16}.}
\label{fig:filtappendix}
\end{figure}

\begin{figure}[H]
\begin{center}
\includegraphics[width=0.64\textwidth]{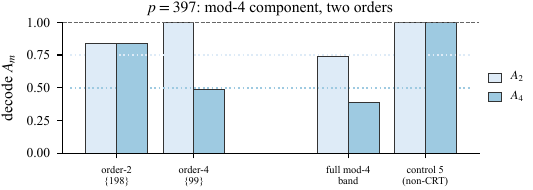}\\[6pt]
\includegraphics[width=0.64\textwidth]{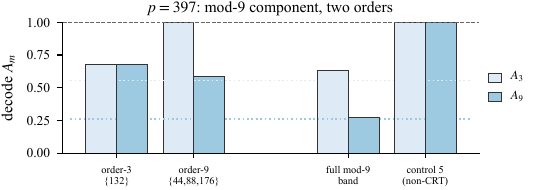}
\end{center}
\caption{The two prime-power streams of $p = 397$, ablated order by order: mod $4$ (top) and mod $9$ (bottom).}
\label{fig:filt397}
\end{figure}

\textbf{Two prime powers in one model: $p = 397$.}
Here $q = 396 = 2^{2} \times 3^{2} \times 11$ carries a power of two and a power of three in the same ReLU model.
The mod-$4$ band has the order-$2$ character $\{198\}$, a single direction at the Nyquist frequency, and the order-$4$ character $\{99\}$.
The mod-$9$ band has the order-$3$ character $\{132\}$ and the order-$9$ characters $\{44, 88, 176\}$.
Both staircases appear (Table~\ref{tab:filt397}, Figure~\ref{fig:filt397}).
Unlike in the ReLU model at $p = 113$, the single-direction order-$2$ level matters here: ablating it takes $A_2$ and $A_4$ down together to $0.842$.
The prime stream of this model is the exception to the band tests.
Ablating the mod-$11$ band leaves $A_{11}$ at $0.79$, far above its baseline of $0.174$, while ablating the mod-$4$ or mod-$9$ band drops it to $0.60$ and $0.67$.
In this model, the mod-$11$ residue is not carried by its own band alone.

\begin{table}[H]
\caption{Per-order ablation at $p = 397$ seed 42: the decodes of each prime-power stream and its base-$\ell$ digits. The rank is the number of directions the ablated band spans.}
\label{tab:filt397}
\begin{center}
\small
\begin{tabular}{llcccc}
\hline
stream & ablated (rank) & $A_{\ell}$ & $A_{\ell^{2}}$ & $d_0$ & $d_1$ \\
\hline
mod $4$ & order $2$, $\{198\}$ ($1$) & $0.842$ & $0.842$ & $0.842$ & $0.874$ \\
        & order $4$, $\{99\}$ ($2$) & $1.000$ & $0.486$ & $1.000$ & $0.486$ \\
        & full band ($3$) & $0.743$ & $0.388$ & $0.743$ & $0.511$ \\
        & control $5$ ($4$) & $1.000$ & $1.000$ & $1.000$ & $1.000$ \\
\hline
mod $9$ & order $3$, $\{132\}$ ($2$) & $0.678$ & $0.678$ & $0.678$ & $0.786$ \\
        & order $9$, $\{44, 88, 176\}$ ($6$) & $1.000$ & $0.584$ & $1.000$ & $0.584$ \\
        & full band ($8$) & $0.634$ & $0.273$ & $0.634$ & $0.395$ \\
        & control $5$ ($4$) & $1.000$ & $1.000$ & $1.000$ & $1.000$ \\
\hline
baseline & & $0.750$ / $0.556$ & $0.500$ / $0.259$ & & \\
\hline
\end{tabular}
\end{center}
\end{table}

\section{Training dynamics at the other primes}
\label{app:dynamics}

The same normalized weight-norm measure on the other two trajectories. Only $p = 83$ uses ReLU;
the other two are GELU models and are not among the nine analyzed elsewhere.
Table~\ref{tab:dyninit} gives the on-band to off-band ratio for every map of all three trajectories.
At initialization it is the mean over five random seeds.

\begin{table}[H]
\caption{On-band to off-band ratio of the normalized weight norm: at initialization, at epochs $100$ and $1{,}000$, at the grok epoch, and at the last snapshot.}
\label{tab:dyninit}
\begin{center}
\small
\begin{tabular}{llccccc}
\hline
trajectory & map & init. & epoch $100$ & epoch $1{,}000$ & grok & end \\
\hline
$p = 83$ ReLU seed 44 & $W_E$ & $1.00$ & $1.03$ & $1.16$ & $1.64$ & $1.63$ \\
 & $W_U$ & $1.00$ & $1.10$ & $1.35$ & $3.79$ & $3.49$ \\
 & head 0 & $1.00$ & $1.65$ & $2.84$ & $32.67$ & $60.38$ \\
 & head 1 & $1.01$ & $2.88$ & $3.95$ & $26.08$ & $61.70$ \\
 & head 2 & $1.01$ & $0.73$ & $1.11$ & $1.26$ & $1.20$ \\
 & head 3 & $1.00$ & $0.89$ & $0.98$ & $1.12$ & $1.05$ \\
\hline
$p = 127$ GELU seed 42 & $W_E$ & $1.00$ & $1.62$ & $1.49$ & $2.35$ & $2.85$ \\
 & $W_U$ & $1.00$ & $1.76$ & $1.23$ & $3.39$ & $7.85$ \\
 & head 0 & $1.01$ & $10.81$ & $4.00$ & $11.36$ & $79.21$ \\
 & head 1 & $1.01$ & $0.72$ & $1.02$ & $1.22$ & $1.13$ \\
 & head 2 & $1.01$ & $2.37$ & $1.71$ & $3.14$ & $80.77$ \\
 & head 3 & $1.00$ & $0.85$ & $1.27$ & $1.39$ & $1.02$ \\
\hline
$p = 131$ GELU seed 17 & $W_E$ & $1.00$ & $1.40$ & $1.42$ & $2.03$ & $2.20$ \\
 & $W_U$ & $1.00$ & $1.49$ & $1.06$ & $3.12$ & $3.84$ \\
 & head 0 & $1.00$ & $4.21$ & $2.39$ & $3.75$ & $3.29$ \\
 & head 1 & $1.01$ & $4.79$ & $2.50$ & $3.09$ & $2.90$ \\
 & head 2 & $1.00$ & $0.98$ & $1.14$ & $0.93$ & $0.93$ \\
 & head 3 & $1.00$ & $1.52$ & $1.12$ & $0.98$ & $0.90$ \\
\hline
\end{tabular}
\end{center}
\end{table}

\begin{figure}[H]
\begin{center}
\includegraphics[width=\textwidth]{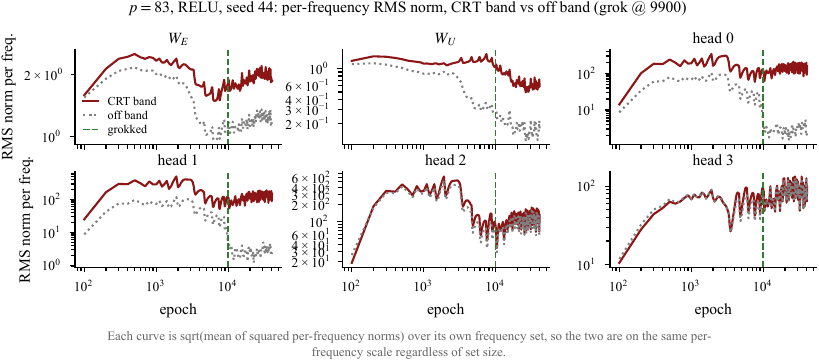}
\end{center}
\caption{$p = 83$ ReLU seed 44. Heads 0 and 1 separate by roughly a factor of $60$ between the
two bands by the end of training, while heads 2 and 3 never separate. This is the longest
trajectory in the set, running to epoch $40{,}500$ against a grok epoch of $9900$, so it shows the
cleanup phase most completely.}
\label{fig:dyn83}
\end{figure}

\begin{figure}[H]
\begin{center}
\includegraphics[width=\textwidth]{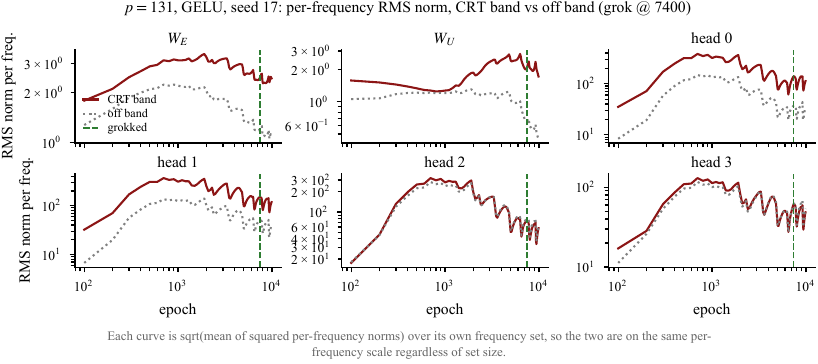}
\end{center}
\caption{$p = 131$ GELU seed 17. The same two-good-two-flat pattern appears, with heads 0 and 1
separating and heads 2 and 3 staying together, but at smaller magnitude. This trajectory reaches
$100\%$ at epoch $7400$ and the kept snapshots stop at $8900$, so it covers only the first
$1500$ epochs of cleanup and should be read as under-observed rather than as a negative result.}
\label{fig:dyn131}
\end{figure}

\begin{figure}[H]
\begin{center}
\includegraphics[width=\textwidth]{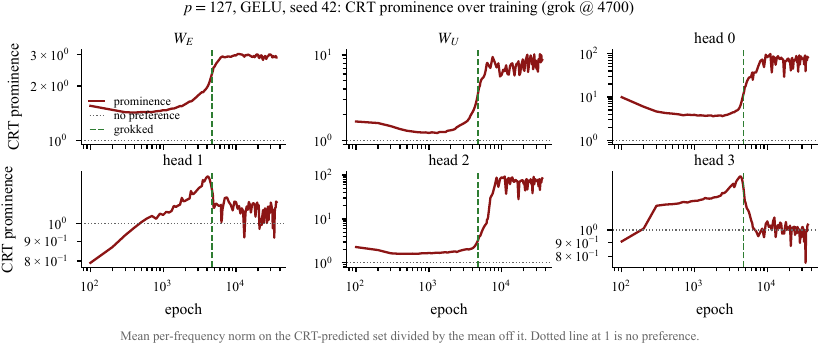}
\end{center}
\caption{The same trajectory as Figure~\ref{fig:dynamics} summarized as a single ratio per
structure: the mean per-frequency norm on the CRT band divided by the mean off it. This is the
statistic the converged-weight analysis reports, tracked from the first snapshot. It is a ratio,
so it cannot distinguish the CRT band growing from the off band shrinking; the two-curve figures
above are what separate those.}
\label{fig:dynprom}
\end{figure}

\section{Neurons in detail}
\label{app:neurons}

\textbf{Grids and the stream assignment.}
Each neuron's preactivation at the answer position is a function of the input pair.
We store it as a $q \times q$ grid $X_n(\alpha, b)$ and split it by its row and column means:
\begin{equation}
X_n(\alpha, b) \;=\; \mu_n + A_n(\alpha) + B_n(b) + I_n(\alpha, b).
\end{equation}
$A_n$ depends on $a$ alone, $B_n$ on $b$ alone, and $I_n$ is the interaction.
$A_n + B_n$ explains $0.99$ to $1.00$ of the variance of the median neuron in every model.
Untrained networks give the same, so this is a property of one attention layer, not of the CRT.
We take the spectrum of $A_n$ in discrete-log order and of $B_n$ in natural order.
A neuron's stream is the CRT band with most of that energy, and its purity is that band's share.

\textbf{Residue and harmonic fits.}
The residue model fits $X_n$ by a function of $r_\alpha$ plus a function of $r_b$.
Its null is the same fit on $200$ random partitions of $\mathbb{Z}/q\mathbb{Z}$ into $m$ equal classes, a control task in the sense of \citet{hewitt2019designing}.
The harmonic model is Equation~\ref{eq:template} on the units, with one harmonic per operand and a separate value for residue $0$ ($7$ parameters).
Table~\ref{tab:neuronfits} gives the median $R^{2}$ of both models for every stream.
In untrained networks the residue model stays below its null and the harmonic model at $0.10$ or less.

\begin{figure}[H]
\begin{center}
\includegraphics{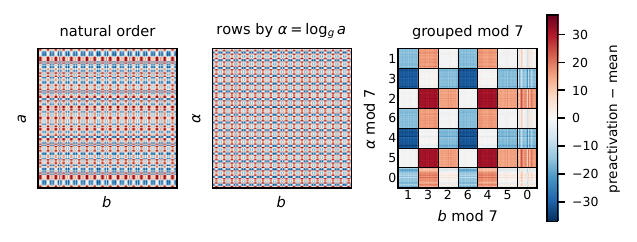}
\end{center}
\caption{One mod-$7$ neuron of $p = 127$ seed 43. Grouped, the blocks are nearly flat and form a plaid of period $3$ in $L$: one cosine per operand with harmonic $j = 2$ (single-harmonic $R^{2} = 0.98$).}
\label{fig:neuron127}
\end{figure}

\begin{figure}[H]
\begin{center}
\includegraphics{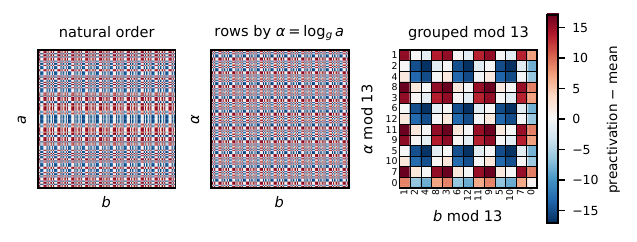}
\end{center}
\caption{One mod-$13$ neuron of $p = 131$ seed 17. The plaid has period $4$ in $L$: harmonic $j = 3$ (single-harmonic $R^{2} = 1.00$).}
\label{fig:neuron131}
\end{figure}

\textbf{Two more neurons.}
Figures~\ref{fig:neuron127} and~\ref{fig:neuron131} show one neuron of a mod-$7$ and of a mod-$13$ stream in the style of Figure~\ref{fig:neuron}.
In the grouped panel, the residues follow the stream logarithm $L$, with residue $0$ last.

\begin{table}[H]
\caption{Median $R^{2}$ per stream over the neurons assigned to it: residue model, the 95th percentile of its random-partition null, and the single-harmonic model (prime streams only).}
\label{tab:neuronfits}
\begin{center}
\small
\begin{tabular}{lccccc}
\hline
model & $m$ & neurons & residue $R^{2}$ & null (95\%) & harmonic $R^{2}$ \\
\hline
$p = 83$ seed 44 & $2$ & $38$ & $0.96$ & $0.04$ & --- \\
$p = 83$ seed 44 & $41$ & $474$ & $0.99$ & $0.58$ & $0.99$ \\
$p = 83$ seed 45 & $2$ & $46$ & $0.84$ & $0.03$ & --- \\
$p = 83$ seed 45 & $41$ & $466$ & $0.99$ & $0.58$ & $0.92$ \\
$p = 83$ seed 46 & $2$ & $59$ & $0.97$ & $0.04$ & --- \\
$p = 83$ seed 46 & $41$ & $453$ & $0.99$ & $0.58$ & $0.99$ \\
$p = 127$ seed 43 & $2$ & $75$ & $0.58$ & $0.02$ & --- \\
$p = 127$ seed 43 & $9$ & $275$ & $0.76$ & $0.10$ & --- \\
$p = 127$ seed 43 & $7$ & $162$ & $0.76$ & $0.08$ & $0.71$ \\
$p = 127$ seed 45 & $2$ & $47$ & $0.96$ & $0.02$ & --- \\
$p = 127$ seed 45 & $9$ & $249$ & $0.92$ & $0.10$ & --- \\
$p = 127$ seed 45 & $7$ & $216$ & $0.93$ & $0.09$ & $0.93$ \\
$p = 127$ seed 46 & $2$ & $45$ & $0.86$ & $0.02$ & --- \\
$p = 127$ seed 46 & $9$ & $273$ & $0.89$ & $0.10$ & --- \\
$p = 127$ seed 46 & $7$ & $194$ & $0.80$ & $0.08$ & $0.76$ \\
$p = 131$ seed 17 & $2$ & $131$ & $0.80$ & $0.03$ & --- \\
$p = 131$ seed 17 & $5$ & $184$ & $0.97$ & $0.06$ & $0.97$ \\
$p = 131$ seed 17 & $13$ & $197$ & $1.00$ & $0.14$ & $0.93$ \\
$p = 131$ seed 67 & $2$ & $40$ & $0.96$ & $0.02$ & --- \\
$p = 131$ seed 67 & $5$ & $234$ & $0.70$ & $0.06$ & $0.64$ \\
$p = 131$ seed 67 & $13$ & $238$ & $0.98$ & $0.14$ & $0.98$ \\
$p = 131$ seed 69 & $2$ & $54$ & $0.95$ & $0.02$ & --- \\
$p = 131$ seed 69 & $5$ & $290$ & $0.82$ & $0.06$ & $0.82$ \\
$p = 131$ seed 69 & $13$ & $168$ & $0.90$ & $0.14$ & $0.88$ \\
\hline
\end{tabular}
\end{center}
\end{table}

\textbf{Clusters.}
A cluster is the set of neurons of one prime stream that share the same best harmonic $j$, with purity at least $0.7$ and at least three neurons.
Table~\ref{tab:clusters} lists every cluster.
The torus fit regresses the cluster's unit residue cells on $(1, \cos\theta_\alpha, \sin\theta_\alpha, \cos\theta_b, \sin\theta_b)$.
The plane angles are the principal angles between the two operands' coefficient blocks.
When $j = (m-1)/2$, each circle has only two points and the fit is undefined.
Persistent homology uses Ripser on the unit cells in the first four principal components (maximum dimension $2$, $600$ landmarks).
A bar counts when it outlives the longest bar of its dimension over $20$ shuffles of each coordinate across cells.

\begin{table}[H]
\caption{Every harmonic cluster: neurons, distinct angles per circle $(m-1)/\gcd(j, m-1)$, principal components for $99\%$ of the residue-cell variance, the torus fit $R^{2}$, the two angles between the operand planes, and the Betti numbers for clusters with at least $12$ angles per circle.}
\label{tab:clusters}
\begin{center}
\small
\begin{tabular}{lcccccccc}
\hline
model & $m$ & $j$ & neurons & angles & PCs & fit $R^{2}$ & plane angles & Betti \\
\hline
$p = 83$ seed 44 & $41$ & $8$ & $152$ & $5$ & $4$ & $1.000$ & $77^\circ$, $79^\circ$ &  \\
$p = 83$ seed 44 & $41$ & $13$ & $322$ & $40$ & $4$ & $0.999$ & $75^\circ$, $83^\circ$ & $(1, 2, 1)$ \\
$p = 83$ seed 45 & $41$ & $9$ & $123$ & $40$ & $8$ & $0.973$ & $23^\circ$, $63^\circ$ & $(1, 3, 2)$ \\
$p = 83$ seed 45 & $41$ & $13$ & $307$ & $40$ & $4$ & $1.000$ & $82^\circ$, $87^\circ$ & $(1, 2, 1)$ \\
$p = 83$ seed 46 & $41$ & $13$ & $321$ & $40$ & $4$ & $1.000$ & $78^\circ$, $82^\circ$ & $(1, 2, 1)$ \\
$p = 83$ seed 46 & $41$ & $18$ & $127$ & $20$ & $4$ & $0.999$ & $75^\circ$, $76^\circ$ & $(1, 2, 1)$ \\
$p = 127$ seed 43 & $7$ & $2$ & $55$ & $3$ & $5$ & $1.000$ & $9^\circ$, $38^\circ$ &  \\
$p = 127$ seed 43 & $7$ & $3$ & $34$ & $2$ & $3$ & --- & --- &  \\
$p = 127$ seed 45 & $7$ & $2$ & $146$ & $3$ & $4$ & $0.999$ & $0^\circ$, $45^\circ$ &  \\
$p = 127$ seed 45 & $7$ & $3$ & $20$ & $2$ & $2$ & --- & --- &  \\
$p = 127$ seed 46 & $7$ & $1$ & $18$ & $6$ & $2$ & $0.539$ & $1^\circ$, $42^\circ$ &  \\
$p = 127$ seed 46 & $7$ & $2$ & $92$ & $3$ & $5$ & $0.989$ & $26^\circ$, $60^\circ$ &  \\
$p = 127$ seed 46 & $7$ & $3$ & $17$ & $2$ & $1$ & --- & --- &  \\
$p = 131$ seed 17 & $5$ & $1$ & $140$ & $4$ & $5$ & $1.000$ & $43^\circ$, $85^\circ$ &  \\
$p = 131$ seed 17 & $13$ & $1$ & $95$ & $12$ & $7$ & $0.984$ & $28^\circ$, $78^\circ$ & $(1, 2, 2)$ \\
$p = 131$ seed 17 & $13$ & $3$ & $73$ & $4$ & $4$ & $1.000$ & $34^\circ$, $48^\circ$ &  \\
$p = 131$ seed 67 & $5$ & $1$ & $94$ & $4$ & $4$ & $0.808$ & $8^\circ$, $72^\circ$ &  \\
$p = 131$ seed 67 & $5$ & $2$ & $22$ & $2$ & $2$ & --- & --- &  \\
$p = 131$ seed 67 & $13$ & $3$ & $109$ & $4$ & $5$ & $1.000$ & $44^\circ$, $51^\circ$ &  \\
$p = 131$ seed 67 & $13$ & $4$ & $60$ & $3$ & $4$ & $1.000$ & $0^\circ$, $16^\circ$ &  \\
$p = 131$ seed 69 & $5$ & $1$ & $185$ & $4$ & $5$ & $1.000$ & $2^\circ$, $65^\circ$ &  \\
$p = 131$ seed 69 & $13$ & $3$ & $49$ & $4$ & $4$ & $1.000$ & $79^\circ$, $86^\circ$ &  \\
$p = 131$ seed 69 & $13$ & $4$ & $56$ & $3$ & $3$ & $1.000$ & $1^\circ$, $4^\circ$ &  \\
\hline
\end{tabular}
\end{center}
\end{table}

\section{Rotation in detail}
\label{app:rotation}

\textbf{Method.}
For each harmonic cluster of stream $m$, the fit of Equation~\ref{eq:torus} on the unit residue cells gives $\mathbf{c}$ and $M$.
For each input, we decode the torus position $\mathbf{z} = (\mathbf{x}_C - \mathbf{c}) M^{+}$, turn $(\cos\theta_\alpha, \sin\theta_\alpha)$ by $R(\Delta)$, and write back $\mathbf{x}_C + (\mathbf{z}' - \mathbf{z}) M$.
Every cluster turns by $\Delta = 2\pi j t/(m-1)$ with its own $j$, so all clusters move operand $a$ by the same $t$ steps of $L$.
The tests use every input whose two residues mod $m$ are units.
The prediction is computed per stream.
The turned stream's residue becomes $\psi^{t} r_\alpha r_b \bmod m$, every other stream keeps the answer's residue, and the CRT maps the tuple back to one answer.

\textbf{A worked example.}
Take $p = 131$ and the input $a = 3$, $b = 7$, whose answer is $91$.
Then $\alpha = \log_2 3 = 72$ and $\gamma = 72 \cdot 7 \bmod 130 = 114$, with residues $(0, 4, 10)$ modulo $(2, 5, 13)$.
In the mod-$13$ stream, $r_\alpha = 72 \bmod 13 = 7$, $r_b = 7$ and $\psi = 2$.
One step of $L$ multiplies a residue by $\psi$.
Table~\ref{tab:rotexample} follows each turn through the stream; the mod-$2$ and mod-$5$ residues of the answer never change.

\begin{table}[H]
\caption{Turning the mod-$13$ stream of $p = 131$ seed 17 on the input $a = 3$, $b = 7$. The predicted answer is $g^{\gamma'}$ for the $\gamma'$ with the listed residues.}
\label{tab:rotexample}
\begin{center}
\small
\begin{tabular}{lccccc}
\hline
turn & $r_\alpha$, $r_b$ & product mod $13$ & residues of $\gamma'$ & predicted answer & model \\
\hline
none & $7$, $7$ & $10$ & $(0, 4, 10)$ & $91$ & $91$ \\
$a$ by $1$ & $1$, $7$ & $7$ & $(0, 4, 7)$ & $43$ & $43$ \\
$a$ by $2$ & $2$, $7$ & $1$ & $(0, 4, 1)$ & $9$ & $9$ \\
$a$ by $+1$, $b$ by $-1$ & $1$, $10$ & $10$ & $(0, 4, 10)$ & $91$ & $91$ \\
$a$ by $+1$, $b$ by $+1$ & $1$, $1$ & $1$ & $(0, 4, 1)$ & $9$ & $9$ \\
\hline
\end{tabular}
\end{center}
\end{table}

\begin{figure}[H]
\begin{center}
\includegraphics[width=\textwidth]{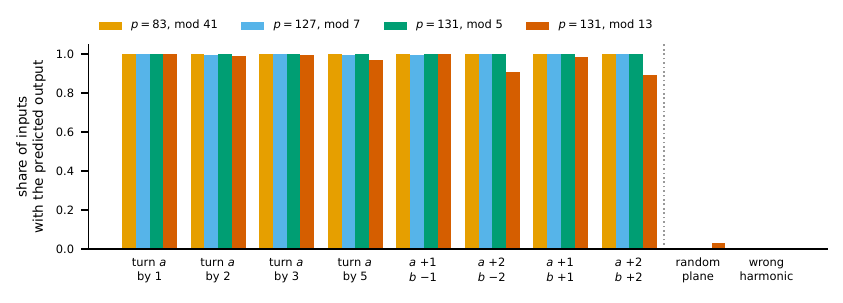}
\end{center}
\caption{Share of inputs whose answer is the predicted one, for each operation (group) and stream (bar): $p = 83$ seed 44, $p = 127$ seed 43 and $p = 131$ seed 17. ``$a + 1$, $b - 1$'' should leave the answer unchanged; ``$a + 1$, $b + 1$'' should shift it by two steps. The two groups after the dotted line are controls.}
\label{fig:rotbars}
\end{figure}

\textbf{Every test.}
Figure~\ref{fig:rotbars} gives every test on the display seed of each prime.
Turning operand $a$ by $1$, $2$, $3$ or $5$ steps gives the predicted answer on $0.97$ to $1.00$ of inputs.
Turning $a$ forward and $b$ backward leaves the answer unchanged on $0.91$ to $1.00$.
Turning both forward shifts the answer by twice the turn on $0.89$ to $1.00$.
The two controls rotate a random plane of each cluster's coordinates, or turn each cluster with the angle of a wrong harmonic.
They hit the prediction on at most $0.03$ of inputs.

\begin{figure}[H]
\begin{center}
\includegraphics[width=\textwidth]{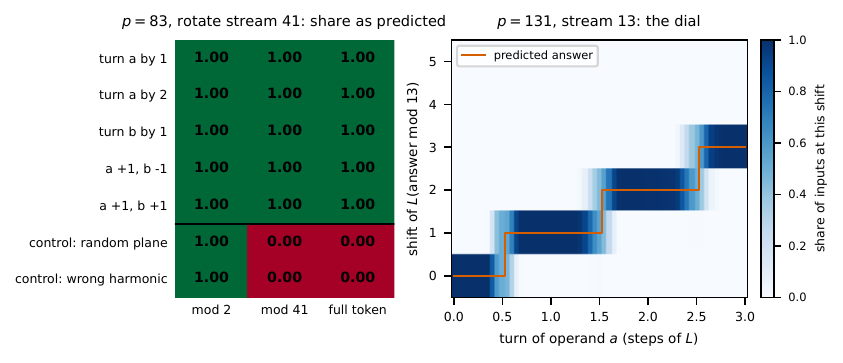}
\end{center}
\caption{Left: rotating the mod-$41$ stream of $p = 83$ seed 44. Each cell is the share of inputs whose answer residue (column) comes out as predicted; the controls are below the line. Right: turning operand $a$ continuously in the mod-$13$ stream of $p = 131$ seed 17. Blue: share of inputs at each shift of the answer; orange: the shift predicted by summing the clusters' cosines.}
\label{fig:rotation}
\end{figure}

\textbf{Which residue moves, and the dial.}
Figure~\ref{fig:rotation} (left) shows which residue of the answer moves.
Only the rotated stream's residue changes, and the mod-$2$ residue stays in place under every operation, including the controls.
Turned continuously (right), the answer moves one residue at a time and switches at the half step.
Summing the clusters' cosines predicts where it switches.

\end{document}